\documentclass[10pt,twocolumn,letterpaper]{article}

\usepackage[pagenumbers]{cvpr} 
\usepackage{etoolbox}
\makeatletter
\patchcmd{\@maketitle}{\vspace*{24pt}}{\vspace*{5pt}}{}{\PackageWarning{main}{title patch failed}}
\makeatother

\newcommand{\linefill}{\leaders\hrule height 3.4pt depth -3.0pt\hfill\kern0pt}
\usepackage{booktabs, graphicx, listings, float}
\usepackage{xcolor}
\newcommand{\cut}[1]{\textcolor{red}{\footnotesize[cut]}}

\definecolor{cvprblue}{rgb}{0.21,0.49,0.74}
\usepackage[pagebackref,breaklinks,colorlinks,allcolors=cvprblue]{hyperref}

\def\confName{CVPR}
\def\confYear{2027}

\usepackage{etoc}

\usepackage{bibunits}
\defaultbibliographystyle{ieeenat_fullname}
\defaultbibliography{main}

\title{
    \LARGE \includegraphics[height=1.5\fontcharht\font`A]{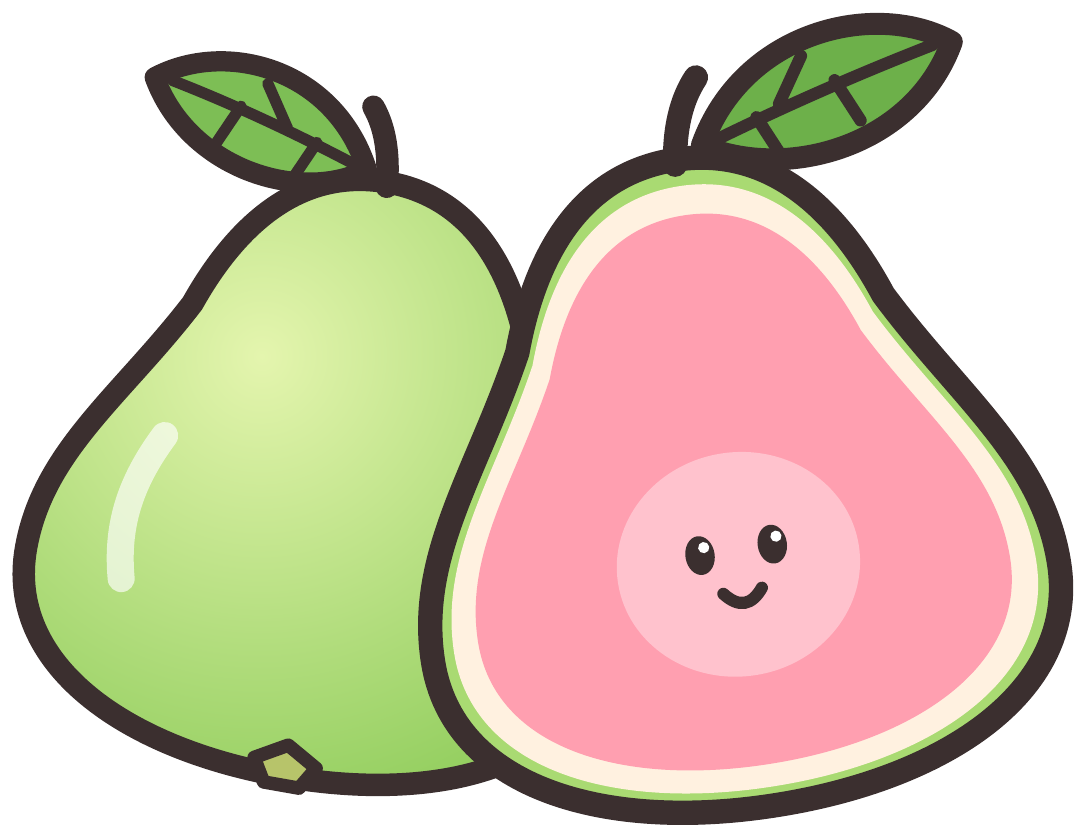}
    GUAVA: GUiding Adaptation to Virtually Any Modality
}

\author{
Michelle Li\textsuperscript{1}, Milan Ganai\textsuperscript{1},
Marco Pavone\textsuperscript{1\,2}\\
\textsuperscript{1}Stanford University, \textsuperscript{2}NVIDIA\\
{\tt\small \{mli8, mganai, pavone\}@stanford.edu }
}

\hypersetup{pdfkeywords={Modality Onboarding, Data Efficiency, Multimodal Learning}}

\begin{document}
\addtocontents{toc}{\protect\setcounter{tocdepth}{-1}}
\twocolumn[{%
\renewcommand\twocolumn[1][]{#1}%
\maketitle
\begin{center}
    \centering
    \includegraphics[width=\textwidth]{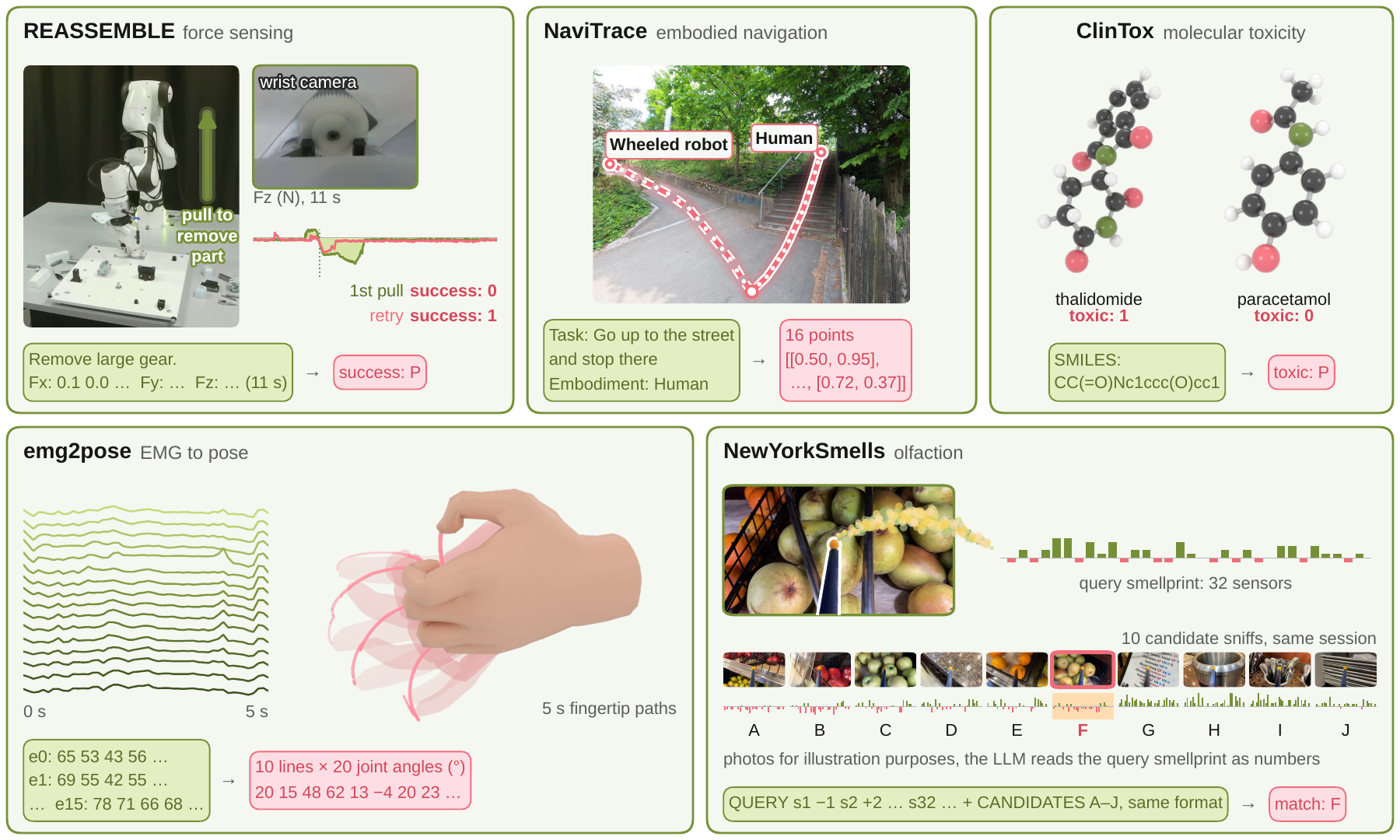}
    \captionof{figure}{\textbf{Overview of modality onboarding across five diverse tasks.} We study whether pre-trained language models can adapt to unfamiliar input and output modalities using limited labeled data. Our benchmark spans robotic force sensing (REASSEMBLE), embodiment-aware navigation (NaviTrace), electromyography-based hand pose estimation (emg2pose), olfactory object re-identification (NewYorkSmells), and molecular toxicity prediction (ClinTox). These tasks encompass heterogeneous sensory representations and prediction objectives, ranging from binary classification and candidate matching to structured continuous outputs. We evaluate how effectively different adaptation strategies leverage supervision to acquire capabilities beyond those encountered during pre-training.}
    \label{fig:intro}
\end{center}%
}]
\begin{abstract}
The physical world contains a wide range of modalities that are largely absent from foundation model pre-training, many of which may never be represented in internet-scale datasets. While modern foundation models have demonstrated increasing effectiveness in limited-data settings, it remains unclear whether these capabilities extend beyond text and images. To this end, we investigate \emph{modality onboarding}, the adaptation of pre-trained models to novel input and output spaces. We specifically study how to best use the weights of a large pre-trained model to improve performance on low-data prediction challenges. Our study focuses on five such modalities: force, embodied navigation, EMG to pose, olfaction, and molecular toxicity, each selected to test a distinct dimension of modality onboarding. We systematically compare in-context, parametric, and agentic harness methods alongside specialist baselines across data budgets ranging from as few as 16 examples to full datasets. With few examples, the typical NLP assumption may be that leveraging the general knowledge of large foundation models is the most promising approach, but we find that doing so is not always straightforward when the inputs are unfamiliar. Across modalities, in-context methods alone provide limited benefits, while parametric methods and agentic harnesses enable substantially stronger adaptation. We also study scaling curves to quantify how difficult it is to learn each modality and how data-efficiently each method learns, and then identify specific design choices that facilitate onboarding new modalities. Together, these findings provide practical guidance for GUiding Adaptation to Virtually Any (GUAVA) new modality, highlighting the opportunities and challenges of adapting foundation models beyond their original training domains. More broadly, we view modality onboarding as a promising path toward foundation models that keep learning after training. As LLMs increasingly become the common interface to new sensors and data sources, the ability to adapt in a data-efficient manner to previously unseen modalities could be central to building general-purpose intelligent systems.
\end{abstract} 

\section{Introduction}
\label{sec:intro}
Foundation models are pre-trained on vast amounts of text and images, but on very little of the rest of the physical world. Modalities such as touch and smell are scarcely represented in pre-training, and for many of them internet-scale data may never exist. One such setting is new robotics sensors, where progress of new hardware will inevitably take time to catch up with large-scale pre-training. Life sciences face the same challenge, as data is painstaking to collect and often covers only very specific scenarios. Yet these fields remain critical to our understanding of the natural world, and today each one requires its own specialist model, built with expert knowledge to bake in the necessary priors.

As general-purpose foundation models become more capable, they are increasingly effective in limited-data settings, leveraging knowledge acquired during pre-training through techniques such as in-context learning (ICL) and low-rank adaptation (LoRA) \cite{brown2020language, hu2021lora}. These capabilities have primarily been demonstrated in textual domains, on tasks such as factual recall, where approaches based on synthetic question-answer pairs have also shown promise \cite{eyuboglu2026cartridges, lin2026learning}. In these settings, the model is already familiar with the input format and primarily needs to learn new information. Adapting to a new modality is more challenging because the model must also learn to interpret the signal itself. It remains unclear how well existing adaptation techniques extend to unfamiliar modalities with limited training data. We refer to adapting pre-trained models to novel input and/or output modalities as \emph{modality onboarding}. 

We study onboarding on five diverse limited-data modalities (\cref{fig:intro}): force (REASSEMBLE)~\cite{sliwowski2025reassemble}, embodied navigation (NaviTrace)~\cite{windecker2026navitrace}, EMG to pose (emg2pose)~\cite{salter2024emg2pose}, olfaction (NewYorkSmells)~\cite{ozguroglu2025new}, and molecular toxicity (ClinTox)~\cite{gayvert2016data}. With each modality, we explore how to best leverage a large language model (LLM) through three families of methods: in-context methods (ICL and retrieval), parametric methods (fine-tuning), and agentic harnesses (an LLM agent that writes code or instructions for itself). We study these and compare to current domain-specific published specialist methods. We evaluate each method at every budget from 16 training examples up to the full dataset.

We analyze the data efficiency of different methods by comparing their relative rankings across data budgets. We also fit scaling curves to quantify the difficulty of learning each modality and the rate at which each method improves with additional data. These analyses reveal that the best adaptation strategy depends on the available data budget, \ie the methods that perform best with very few examples are not necessarily those that perform best with more data. The scaling curves therefore provide a way to identify which methods are most effective at a given budget, as well as which are likely to benefit most from continued data collection. Across modalities, we find that training consistently improves performance over corresponding non-trained approaches, suggesting that models must first learn to interpret unfamiliar signals rather than simply relying on their existing knowledge. Additional examples also generally improve performance, but provide smaller gains once a model has been trained. In contrast to textual tasks, where in-context learning can effectively incorporate new information, directly providing examples of an unfamiliar modality in context offers limited benefits. Interestingly, we find that agentic harnesses can match or surpass direct fine-tuning and domain-specific specialists on certain modalities. By leveraging an LLM's reasoning, data analysis, and tool-use capabilities to construct specialized models, these harnesses offer an alternative route to onboarding new modalities. Together, our empirical study of GUiding Adaptation to Virtually Any (\emph{GUAVA}) Modality provides insights into the opportunities, challenges, and strategies for extending foundation models beyond their original training domains.

Our contributions include: 
\begin{itemize}
    \item We define the task of \emph{modality onboarding} and test across a benchmark spanning five diverse, limited-data modalities: force, embodied navigation, EMG to pose, olfaction, and molecular toxicity.
    \item We systematically compare in-context, parametric, and agentic harness methods across data budgets ranging from 16 examples to full datasets.
    \item We analyze data efficiency and fit scaling curves to quantify the difficulty of learning each modality, identify the most effective methods at different data budgets, and understand which methods benefit most from increased data collection. 
    \item We find that training consistently and significantly improves onboarding performance throughout our budgets, all of which are low data. This can be contrasted to textual domains, where in-context approaches are typically preferred over learning approaches at low and moderate budgets. We believe training is needed to orient the model to the new signal, highlighting a key difference between learning new information and learning to interpret new modalities.
\end{itemize}
\section{Related Work}
\label{sec:related_work}
\subsection{Learning from limited data.} The capabilities of modern foundation models have changed what learning with limited data can achieve. With broad prior knowledge already in place, a modest number of examples can often be enough to pick up a new task. Methods for doing so differ mainly in how the data is used. Parametric approaches directly update the model, or introduce a lightweight external set of trainable parameters, to integrate new information. Standard approaches range from full fine-tuning to LoRA \cite{hu2021lora}. Recent interventions for low-data regimes leverage synthetic data: Active Reading \cite{lin2026learning}, Cartridges \cite{eyuboglu2026cartridges}, and SIEVE \cite{asawa2026sieve} all propose compressing knowledge via synthetic self-generated training data, though they have mostly been tested on text with tasks such as factual recall and long-context reasoning. The alternative is to leave the weights unchanged. In-context learning is the canonical instance, where the relevant information is placed directly in the prompt. This approach comes at the cost of scaling inference compute with context length and is bounded by the context window, which limits how much data can be provided. It can also be paired with retrieval, which selects the most relevant examples for each query \cite{lewis2020retrieval}. Harness approaches go one step further and let the model act on the data through external tool calls and reasoning, where LLM agents can write notes and code. We systematically evaluate these methods and their combinations and ask whether they hold up on modalities the model has rarely seen.

\subsection{New modality integration.} 
\label{sec:related_work_new}
In the multimodal setting, parametric integration typically takes the form of early fusion at token level \cite {liu2023visual,han2024onellm} or cross-attention adapters inserted into the language model \cite{alayrac2022flamingo}. These architectures are effective but have mainly been studied in data-rich settings. Other work writes the signal as text, as has been done for time series, tables, and molecules \cite{gruver2023large,hegselmann2023tabllm,chithrananda2020chemberta}, and our setup follows this route. 

Recently in robotics, MuSe \cite{clark2026multisensory} adds force-torque sensing to a pre-trained video-action model by exploiting paired multi-sensory data through world modeling. MuSe studies a setting where the new modality is recorded in sync with video and makes up a substantial share of the robot data. A different option is tool use: MuseVLA \cite{liu2026musevla} treats novel sensors (thermal, acoustic, radar) as callable tools, converting a sensor reading into a ``grounded sensor image" that the frozen vision-language backbone can already interpret. This preserves the base model's original capabilities, but may limit understanding of the new sensors.

We study a complementary setting to such works. Our study covers five unique modalities, each with orders of magnitude less data than the pretraining corpus and none with synchronized recordings in a modality the model already understands. We evaluate how well and how data-efficiently methods onboard new modalities over a range of data budgets from few to full dataset, and compare fine-tuning, in-context, and harness approaches as distinct routes to modality onboarding.
\section{GUAVA New Modalities: \\
Studying Modality Onboarding}
\label{sec:methods}
We study modality onboarding through a systematic comparison of adaptation strategies across five tasks involving diverse input and output modalities. To support controlled comparisons, we standardize task interfaces, training budgets, and evaluation protocols. We first describe the evaluation setup (\cref{sec:benchmark}), followed by the selected tasks (\cref{sec:methods_modalities}) and adaptation methods (\cref{sec:methods_methods}).

\subsection{Evaluation Setup}
\label{sec:benchmark}
We represent each task using a common interface consisting of input-output pairs, a task description, and a modality-specific evaluation metric. Inputs are expressed as text, images, or their combination, allowing the pre-trained LLM to process unfamiliar signals through supported input modalities (as described in \cref{sec:related_work_new}). Each method receives $n$ labeled training examples and a fixed validation set for model selection. Validation labels are not available for parameter updates or agent development. Predictions are generated in a task-specific text format and evaluated using the corresponding scorer. Specialist models operate on their native input representations but are evaluated using the same metrics.

We evaluate each method on nested training subsets, increasing the number of labeled examples by a factor of four, beginning with 16 examples (16, 64, 256, 1{,}024, $\ldots$) and ending with the full training split. All methods are evaluated on the same held-out test sets across budgets and random seeds. Dataset statistics are provided in \cref{tab:data_splits}.

\begin{table}
    \caption{Data splits across modalities, sorted by training set size.}
    \label{tab:data_splits}
    \centering
    \resizebox{\columnwidth}{!}{
    \begin{tabular}{@{}lrrrr@{}}
      \toprule
      Modality & Train ($\downarrow$) & Validation & Test & Total \\
      \midrule
      Force sensing (REASSEMBLE) & 516 & 112 & 302 & 930 \\
      Embodied navigation (NaviTrace) & 890 & 301 & 318 & 1,509 \\
      Molecular toxicity (ClinTox) & 1,034 & 148 & 296 & 1,478 \\
      Olfaction (NewYorkSmells) & 4,744 & 387 & 682 & 5,813 \\
      EMG to pose (emg2pose) & 103,866 & 2,026 & 3,267 & 109,159 \\
      \bottomrule
    \end{tabular}
    }
\end{table}

\subsection{Evaluation Tasks}
\label{sec:methods_modalities}
We select five tasks that vary along three dimensions relevant to modality onboarding: familiarity to pre-trained LLMs, output structure, and dataset size. Force measurements, surface electromyography (sEMG), and electronic nose \cite{sensigent_cyranose320} readings represent sensory signals rarely encountered during language-model pre-training, whereas molecular SMILES representations and navigation images are comparatively established. The tasks span binary classification, candidate matching, and structured continuous prediction. Training sets range from 516 to 103{,}866 examples, enabling comparisons across data regimes. All tasks are derived from public datasets with established specialist or classical baselines.

\textbf{Force sensing (REASSEMBLE)} \cite{sliwowski2025reassemble}.
REASSEMBLE contains teleoperated, contact-rich robotic assembly and disassembly demonstrations. We formulate a force-only action success prediction task, restricted to \texttt{remove} actions. Given the part name and three-axis gripper force $(F_x,F_y,F_z)$ over an 11-second window around the onset of pulling, the model predicts removal success as \texttt{success:P}. Performance is measured by AUROC. 

\textbf{Embodied navigation (NaviTrace)} \cite{windecker2026navitrace}.
NaviTrace evaluates embodiment-aware navigation planning from visual observations. Given a scene image, navigation instruction, and robot embodiment (e.g., wheeled or legged), the model predicts a path as a sequence of normalized waypoints. Successful predictions must account for environmental constraints and embodiment-specific traversability. We retain the official benchmark prompts and scoring protocol, but because ground-truth paths vary in length and the original metric heavily penalizes mismatched waypoint counts, we resample both ground-truth and predicted paths to 16 waypoints before scoring. This shifts the evaluation toward path shape and placement and away from the number of predicted points.

\textbf{EMG to pose (emg2pose)} \cite{salter2024emg2pose}.
This task predicts hand joint angles from wrist sEMG recordings. Each input consists of a five-second, 16-channel signal serialized as $16 \times 50$ activity values. LLMs predict joint angles at 10 temporal positions. We report mean absolute error (MAE) in degrees and Spearman correlation over time. Validation and test sets contain unseen users performing unseen movements, while the training set comprises 103{,}866 five-second windows.

\textbf{Olfaction (NewYorkSmells)} \cite{ozguroglu2025new}.
NewYorkSmells contains odor measurements collected across New York City using an electronic nose with 32 polymer sensors \cite{sensigent_cyranose320}. We construct an object re-identification task using pairs of consecutive measurements of the same object. Each episode contains a query smellprint and ten candidate measurements from the same recording session. Each smellprint is represented by the standardized peak response of each sensor relative to ambient air. The model selects the matching candidate using the format \texttt{match:X}, and performance is measured by top-1 accuracy. We partition recording sessions by location and day to prevent environmental leakage across splits.

\textbf{Molecular toxicity (ClinTox)} \cite{gayvert2016data}.
ClinTox contains molecules annotated with binary clinical-trial toxicity outcomes, distributed through Therapeutics Data Commons \cite{huang2021therapeutics}. Molecules are represented as SMILES strings, and the model predicts toxicity-related clinical-trial failure as \texttt{toxic:P}. We use AUROC as the primary metric and construct random molecule-level training, validation, and test splits. Each training budget contains at least one positive and one negative example.

\subsection{Adaptation Methods}
\label{sec:methods_methods}
We compare three approaches to adapting a pre-trained LLM with limited data, namely in-context methods (examples in the prompt), parametric methods (Parameter-Efficient Fine-Tuning), and agentic harnesses (model-written instructions or code). We additionally evaluate combinations of in-context and parametric adaptation. Task-specific specialists serve as reference baselines.

Unless otherwise stated, LLM-based prediction uses Qwen3.6-35B-A3B \cite{qwen36_35b_a3b} with thinking disabled. Let $\mathcal{D}_n=\{(x_i,y_i)\}_{i=1}^{n}$ denote the labeled training set at budget $n$, $\tau$ the task description, and $p_\theta$ the pre-trained LLM. For in-context and parametric methods, predictions take the form
\begin{equation}
  \hat{y} = \arg\max_y p_{\theta,\omega}
  \big(y \mid \tau, c(x), x\big),
  \label{eq:predict}
\end{equation}
where $c(x)$ denotes the labeled examples included in the prompt and $\omega$ denotes any learned adaptation parameters. For methods without parameter adaptation, $\omega=\emptyset$. In practice, we approximate the $\arg\max$ with greedy decoding. Hyperparameters and further details for each method are in \cref{tab:app_hparams}.

\textbf{In-context methods.}
\emph{Zero-shot} conditions only on the task description and query input, with $c(x)=\emptyset$. \emph{In-context learning (ICL)} \cite{brown2020language} includes the available training examples in the prompt, $c(x)=\mathcal{D}_n$. For analyses in \cref{sec:results}, if budgets exceed the context window, we carry over performance from the largest budget that fits.

\emph{Retrieval-augmented generation (RAG)} \cite{lewis2020retrieval} instead selects the $k=5$ nearest labeled examples:
\begin{equation}
  c(x) =
  \operatorname*{top\text{-}k}_{(x_i,y_i)\in\mathcal{D}_n}
  \cos\big(\phi(x),\phi(x_i)\big),
  \label{eq:rag}
\end{equation}
where $\phi$ is a modality-dependent representation. 

\emph{RAG-learned} introduces an EPR-style \cite{rubin2022learning} re-ranker over the 20 nearest retrieved examples, trained to favor examples that most increase the likelihood of the correct answer. 

\textbf{Parametric methods.}
All parametric methods are Parameter-Efficient Fine-Tuning (PEFT) methods. We freeze the pre-trained parameters $\theta$ and optimize a small set of task-specific parameters $\omega$ using the negative log-likelihood objective
\begin{equation}
  \mathcal{L}(\omega)=
  -\sum_{(x,y)\in\mathcal{D}_n}
  \log p_{\theta,\omega}
  \big(y\mid \tau,c(x),x\big).
  \label{eq:loss}
\end{equation}

\emph{LoRA} \cite{hu2021lora} applies low-rank updates $W'=W+\frac{\alpha}{r}BA$, where $B\in\mathbb{R}^{d_{\mathrm{out}}\times r}$ and $A\in\mathbb{R}^{r\times d_{\mathrm{in}}}$, with $c(x)=\emptyset$. 

\emph{ICL-FT}, \emph{RAG-FT}, and \emph{RAG-learned-FT} combine LoRA adaptation with their corresponding in-context methods. The model is fine-tuned while conditioning on the examples selected by each method, allowing it to learn to use the additional context.

\emph{KV-prefix}, following Prefix Tuning \cite{li2021prefix} and Cartridges \cite{eyuboglu2026cartridges}, learns a prefix of $m=256$ positions that the frozen model reads before every prompt. It is initialized from the model's own state after reading the start of the task description. As with LoRA, $c(x)=\emptyset$.

\textbf{Agentic harness.}
The agentic harness uses an LLM to construct a task-specific package of instructions, executable code, and optionally trained models. We instantiate a teacher agent (Qwen Code, same model with thinking enabled) and a student model configured identically to the other prediction methods. The teacher operates in an isolated sandbox with access only to the training data and the student model.

During development, the teacher iteratively refines its package by evaluating candidates with fresh student instances on training data subsets it holds out for internal validation.  We repeat this process for several teacher sessions, or rounds, each building on the previous ones. A fresh student conditioned on the package from each round is then scored on the held-out validation set $\mathcal{D}_{\mathrm{val}}$, whose data and scores the teacher never sees. Letting $\pi_t$ denote the package produced in round $t$ ($\pi_0$ being the empty package, \ie the unaided student) and $s$ the primary evaluation metric, we select 
\begin{equation}
  t^\star =
  \arg\max_t s\big(\pi_t;\mathcal{D}_{\mathrm{val}}\big).
  \label{eq:round}
\end{equation}
At inference, a fresh student conditioned on $\pi_{t^\star}$ and equipped with tool-use predicts $\hat{y}$ for each test input $x$.

\begin{figure*}[t]
  \centering
  \includegraphics[width=\textwidth]{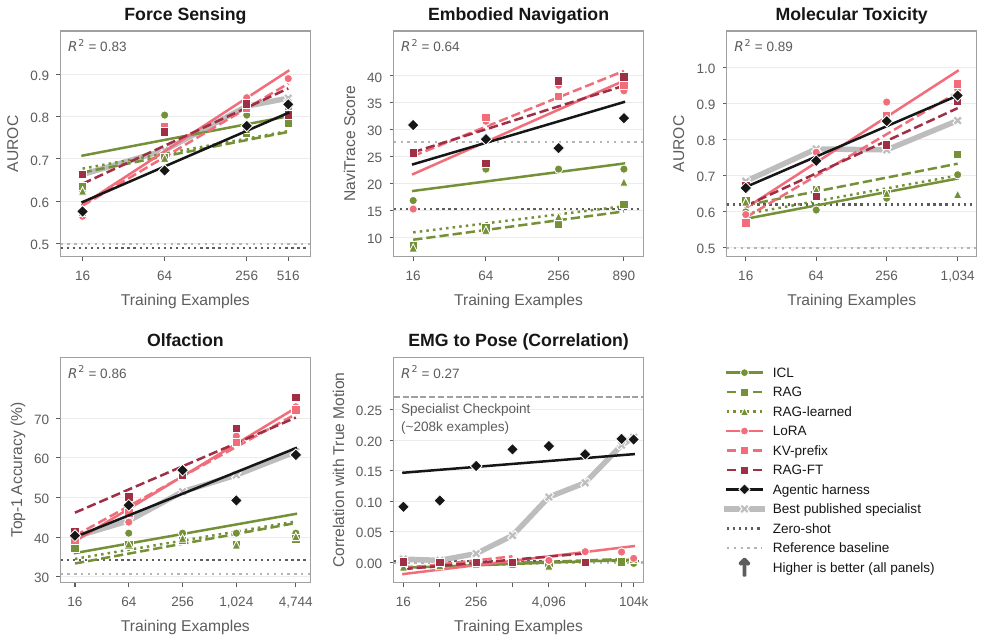}
  \caption{\textbf{Learning curves for each modality and method.} Each modality is shown in a subplot, and each point represents test set performance after training the specified method on the specified data budget. The y-axis is the modality-specific score, where higher is better across modalities. Scaling curves are overlaid over the points, and the $R^2$ of the scaling curve fit is in the top-left corner.}
  \label{fig:scaling_factors}
\end{figure*}

\subsection{Scaling Curves}
\label{sec:methods_scaling}
We investigate how onboarding performance scales with training data across modalities and adaptation methods. To this end, we fit a model that separates the effects of data availability, modality difficulty, and adaptation strategy.

\textbf{Functional form.} We model the performance of method $m$ on modality $v$ with $n$ training examples as
\begin{equation}
\hat{P}(m, v, n) = a_{m,v} + g_v \, b_m \log_2 n.
\label{eq:scaling}
\end{equation}
Performance often scales roughly linearly in $\log n$ over a limited range of budgets \cite{sun2017revisiting,kaplan2020scaling}, so each doubling of data adds a fixed amount. The first term, $a_{m,v}$, roughly captures how well method $m$ performs on modality $v$ at extremely low data, as the fitted value at $n = 1$. We fit this intercept separately for every curve so that differences in starting performance do not affect the estimated slopes. The term $g_v$ captures how difficult a modality $v$ is to learn, where a smaller $g_v$ reflects a harder modality. The term $b_m$ captures how well method $m$ can take advantage of more data, normalized so the average $b_m$ is 1.

\textbf{Model fitting.} To estimate $(a, g, b)$, we minimize the squared error between predicted and observed scores:
\begin{equation}
\min_{a,\, g,\, b} \; \sum_{v} \frac{1}{s_v^2} \sum_{m,\, n} \Big( \hat{P}(m, v, n) - P_{m,v,n} \Big)^2.
\label{eq:scaling_fit}
\end{equation}
$P_{m,v,n}$ is the observed score averaged over seeds. $s_v$ is the standard deviation of the scores on modality $v$, which keeps metrics with large values from dominating the fit. Because $g$ and $b$ multiply, we fit by alternating least squares, solving for $g$ with $b$ fixed and vice versa until convergence. Zero-shot does not change across data budgets and is left out.
\section{Experiments}
\label{sec:results}
We organize the results around three main goals. First, we present performance metrics across all methods and modalities and identify trends (\cref{sec:results_performance}). Then, we seek to understand the scaling behavior of the methods across modalities and data budgets (\cref{sec:results_scaling}). Finally, we identify specific design choices that tend to help onboard new modalities in general (\cref{sec:results_design}).

For clarity, the following evaluation focuses on a representative subset of methods. We define each modality task at each training budget as a setting, and run 3 seeds for every setting. We evaluate the metrics for each benchmark as specified in \cref{sec:methods_modalities}. Beyond the LLM methods, we also compare against specialist baselines (classical ML methods). Expanded results and details of the specialist baselines are in Appendix \cref{app:specialists,app:results}.

\subsection{Performance metrics} 
\label{sec:results_performance}
\Cref{fig:scaling_factors} depicts the performance metrics across data budgets, modalities, and methods. Each point represents the mean test set performance over seeds of a given method after training on $n$ examples, and the solid line shows the fitted scaling curve (\cref{sec:results_scaling}). All modalities were trained on the same set of exponentially growing dataset budgets, with the last point being the full dataset size for each modality. We observe that more data improves performance for most modalities and methods. Encouragingly, the best LLM-based method per modality can match or exceed specialist baselines at most budgets. This is a promising sign that the large pretraining of LLMs can be leveraged to understand new modalities quickly.

\begin{figure}[t]
  \centering
  \includegraphics[width=\columnwidth]{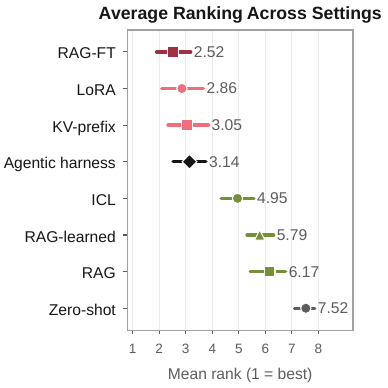}
  \caption{\textbf{Ranking of methods across modalities.} Each method is ranked within each setting (one modality at one budget) by its mean test score over seeds. Then, the ranks are averaged over the settings, with 1 being the highest performer. EMG to pose is ranked by MAE.}
  \label{fig:ranks}
\end{figure}

To understand how different methods compare across modalities, Figure \ref{fig:ranks} shows the average rank of each method over all settings. We see that RAG-FT, LoRA, KV-prefix, and agentic harness tend to perform best. Their differences to each other are not statistically significant, but each outperforms ICL, RAG, RAG-learned, and zero-shot (\cref{tab:app_rank_pairs}). Interestingly, ICL performs relatively poorly averaged across settings. This is contrary to the traditional understanding in NLP, where ICL performs well in limited data regimes, which describe most of our budgets. For novel modalities, training appears to be useful even at these low data budgets, which we examine in \cref{sec:results_design}. The agentic harness achieves similar performance without updating the LLM weights, building task-specific notes or code packages of classical ML models to run. Finally, zero-shot, as expected, performs the worst on average because it is the only method that does not see any data.

\subsection{Scaling behavior} 
\label{sec:results_scaling}

Next, we sought to understand the scaling behavior of the modality onboarding methods. This allows us to quantify which methods learn the fastest and how easily learnable each modality is. Table \ref{tab:scaling} shows the fitted coefficients. The scaling law predicts performance well overall, with an $R^2 = 0.81$ measured using performance values normalized within each modality, though the fit is weaker on embodied navigation and EMG to pose, where individual curves depart from the shared slope (\cref{fig:scaling_factors}). Removing the $g$ or $b$ term lowers $R^2$ to 0.50 or 0.67, respectively, showing that each of the terms is necessary for accurate modeling. We analyze these results in two parts.

First, the $g_v$ coefficient measures how much performance increases per doubling of data on modality $v$, which we use as a measure of how easy the modality is to learn. To compare across modalities, \cref{tab:scaling} reports a normalized $g_v$, the fraction of its initial skill that a typical method gains per doubling of data. We see larger percentages for force sensing, molecular toxicity, and olfaction, meaning those modalities are relatively ``easier'' to learn. The more difficult modalities are EMG to pose and embodied navigation. Based on this ranking, we hypothesize that modalities whose outputs are a class score or a choice among candidates (force sensing, toxicity, and olfaction) tend to be easier to onboard, while those with structured continuous outputs (EMG to pose and navigation) tend to be harder. This could be explained by the training distribution of LLMs, which likely involves many classification and multiple choice questions, or it may reflect difficulties in learning a regression task with limited amounts of data. We also hypothesize that this difficulty may also be due to how well represented a modality is using text, as modalities without a compact textual summary of the input may be harder for an LLM to adapt to. 

\begin{table}[t]
  \caption{\textbf{Scaling curve coefficients.} $g_v$ (top) is normalized to the \% of initial skill gained per doubling of data, \ie $g_v$ divided by the mean score above the no-skill level at 16 examples. Low-data performance is calculated by first ranking methods by the extrapolated intercept $a_{m,v}$ within each modality, and then averaging those ranks across all modalities.}
  \centering
  \small
  \begin{tabular}{@{}lrr@{}}
    \toprule
    Modality & \multicolumn{2}{r@{}}{Difficulty (normalized $g_v$)} \\
    \midrule
    Force sensing & & 34.5 \\
    Molecular toxicity & & 30.7 \\
    Olfaction & & 27.1 \\
    EMG to pose & & 18.4 \\
    Embodied navigation & & 9.5 \\
    \midrule
    & Data efficiency & Low-data performance \\
    Method & ($b_m$) & (avg. $a_{m,v}$ rank) \\
    \midrule
    LoRA & 1.68 & 6.4 \\
    KV-prefix & 1.53 & 5.8 \\
    RAG-FT & 1.20 & 3.2 \\
    Agentic harness & 1.12 & 3.2 \\
    RAG & 0.51 & 3.6 \\
    ICL & 0.49 & 2.6 \\
    RAG-learned & 0.47 & 3.2 \\
    Zero-shot & -- & -- \\
    \bottomrule
  \end{tabular}
    \label{tab:scaling}
\end{table}

\begin{figure*}[t]
  \centering
  \includegraphics[width=\textwidth]{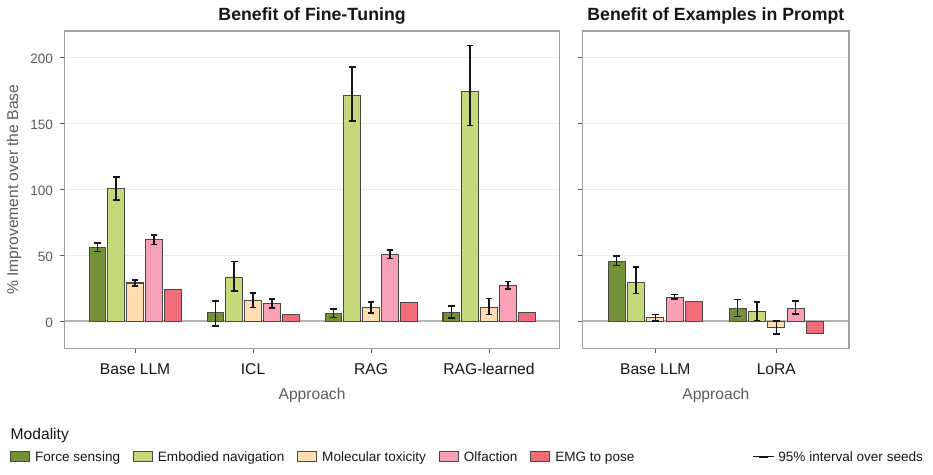}
  \caption{\textbf{Impact of specific design choices on performance.} Left: fine-tuning is helpful for performance on average across all approaches and modalities. Right: including examples in the prompt generally helps performance for both the base LLM and for the LoRA-trained version.}
  \label{fig:training_effect}
\end{figure*}
Second, the $a_{m,v}$ and $b_m$ coefficients measure how good a method is at extremely low data (extrapolated to $n = 1$ below our smallest budget), and how fast a method improves with added data, respectively. Based on these coefficients, LoRA and KV-prefix learn the fastest with more data, but they rank the worst in extrapolated initial performance, possibly because parametric methods overfit when given only a handful of examples. This is consistent with our smallest measured budget $(n=16)$, where LoRA scores below ICL on four of five modalities. On the other hand, methods that provide examples in the prompt, such as ICL, rank best at very low data, but learn less efficiently from new examples. RAG-FT and the agentic harness are a strong middle ground, combining strong initial performance on low data with reasonably fast learning. The agentic harness also stands out on EMG to pose, where it is the only LLM-based method that achieves reasonable correlation, beating out the other LLM-based methods by an order of magnitude. Therefore, for tasks with extremely little data, in-context methods such as ICL are a reasonable starting point. RAG-FT and the agentic harness balance low-data performance with data efficiency, and with more data LoRA and KV-prefix gain the most. Together, these coefficients offer a rough guide for choosing a method when operating under an entirely new modality with a fixed amount of data.

\subsection{Impact of design choices on performance}
\label{sec:results_design}
To understand the performance differences between methods, we isolate the effects of two design choices: fine-tuning and including examples in the prompt. Figure \ref{fig:training_effect} shows the performance improvement from each (left and right, respectively) across all relevant approaches. Here an ``approach'' is a specific recipe or method for learning with context, \eg ICL, RAG, or LoRA. We measure performance with and without the specific design choice being tested to best isolate its effect, averaged over the budgets where both variants ran.

Fine-tuning improves performance on average for every approach and modality. We hypothesize that training is more useful for novel modalities at low data than for text because pretraining contains few to no examples of these signals, so the model must first learn to interpret the signal before it can make use of it.

Including examples in the prompt also helps performance for most modalities, for both the base LLM and the LoRA-trained LLM. However, the effect is smaller once the model is trained, and for the LoRA-trained LLM it slightly hurt performance on molecular toxicity and EMG to pose. Combining the two still helps at smaller budgets ($n \le 64$), where methods that do both rank highest (Appendix \cref{app:scaling}).
\section{Conclusion}
\label{sec:conclusion}
We present GUiding Adaptation to Virtually Any (GUAVA) Modality, a study on modality onboarding adaptation methods across low data and novel regimes. Our findings suggest that onboarding a new modality to large foundation models requires more than the in-context learning capabilities proven effective in textual domains. Successful approaches often require training models to interpret unfamiliar signals or using their reasoning and tool-use capabilities to construct task-specific models. The best approach depends on both the modality and the available data, and our scaling analysis provides a framework for making these choices as data budgets grow. We also identify specific design choices that lead to better onboarding performance. We hope GUAVA modalities can serve as a starting point for understanding how foundation models can continue acquiring new capabilities beyond their original training distributions, ultimately moving toward models that can efficiently adapt to the increasingly diverse sensors and data sources through which we interact with the physical world.
\section*{Acknowledgments}
\label{sec:acknowledgments}
This work was supported by the NSF Graduate Research Fellowship Program, NASA University Leadership Initiative, Stanford Marlowe GPU Cluster~\cite{marlowe2025}, Stanford Google Cloud Platform, DoD High Performance Computing Modernization Program, Thinking Machines Lab, the National Artificial Intelligence Research Resource Pilot, the Bridges-2 system (which is supported by NSF award number OAC-1928147 at the Pittsburgh Supercomputing Center), and the Anvil supercomputer (award NSF-OAC 2005632). The opinions, findings, and conclusions expressed herein are those of the authors and do not necessarily represent those of any aforementioned supporting entity.

{
    \small
    \bibliographystyle{ieeenat_fullname}
    \bibliography{main}
}


\clearpage
\onecolumn
{
    \renewcommand{\twocolumn}[1][]{#1}
    \maketitlesupplementary
}
\appendix
\addtocontents{toc}{\protect\setcounter{tocdepth}{3}}
\tableofcontents

\providecommand{\suppltab}[1]{\input{tables/suppl/#1}}
\providecommand{\fittab}[1]{\resizebox{\ifdim\width>\linewidth\linewidth\else\width\fi}{!}{\input{tables/suppl/#1}}}
\lstdefinestyle{supplprompt}{basicstyle=\ttfamily\scriptsize, breaklines=true, breakatwhitespace=true, columns=fullflexible,
  keepspaces=true, frame=single, framerule=0.3pt, xleftmargin=3pt, xrightmargin=3pt, showstringspaces=false,
  aboveskip=4pt, belowskip=8pt}

\section{Experimental Details}
\label{app:details}
\subsection{Input and Output Examples Across Modalities}
\label{app:modalities}
A summary of the five tasks and how LLMs process and predict in these modalities can be found in \Cref{tab:app_tasks}. Specific training examples are shown in \Cref{tab:app_io_examples}. Finally, complete task descriptions are given in \Cref{app:prompts}.

\begin{table}[H]
\centering\small
\resizebox{\textwidth}{!}{%
\begin{tabular}{@{}llp{0.24\textwidth}llrrrr@{}}
\toprule
Modality & Example & Input Given to the LLM & LLM Answer & Metric & Train ($\downarrow$) / val / test & Tokens \\
\midrule
Force sensing & robot pull to \texttt{remove} assembly board part & part name and $F_x, F_y, F_z$ at 10 Hz for 11s & \texttt{success: P} & AUROC & 516 / 112 / 302 & 1{,}383 \\
Embodied navigation & scene image with requested embodiment to use & image, embodiment, original benchmark's prompt & 16 normalized $[x, y]$ points & NaviTrace score & 890 / 301 / 318 & 513 \\
Molecular toxicity & drug to classify & SMILES string & \texttt{toxic: P} & AUROC & 1{,}034 / 148 / 296 & 59 \\
Olfaction & query sniff with 10 candidates to choose from & 11 smellprints, each 32 standardized sensor responses & \texttt{match: X} & top-1 accuracy & 4{,}744 / 387 / 682 & 1{,}790 \\
EMG to pose & 5 second window of sEMG activity & 16 channels at 10 Hz & 20 joint angles of pose at 2 Hz &
  MAE ($^\circ$), correlation & 103{,}866 / 2{,}026 / 3{,}267 & 3{,}072 \\
\bottomrule
\end{tabular}}
\caption{Broad summary of the five tasks. ``Tokens'' is the length of one example when it is placed in a prompt as an exemplar.}
\label{tab:app_tasks}
\end{table}

\begin{table}[H]
\centering\small
\fittab{io_examples}
\caption{One training example of each modality. See system message for task description (\cref{app:prompts}).}
\label{tab:app_io_examples}
\end{table}

\subsection{Scoring details}
\label{app:scoring}
\paragraph{Force sensing.}
We use \texttt{remove}, the action class with the cleanest force signals in REASSEMBLE (tasks on NIST Assembly Task Board \#1 \cite{kimble2022performance}), and define a force-only success prediction task to test whether outcome can be read without visual input. We keep every \texttt{remove} action whose vertical force shows a pull ($F_z < -2$\,N) and cut a fixed 11\,s window from the continuous recording, from 3\,s before the pull starts to 8\,s after it. Aligning on pull onset with a fixed window keeps the teleoperator's gripper release from marking the outcome. We test on two held-out days and use eight recordings from the remaining days as validation. AUROC needs a ranking, but a trained model's written answer to a binary task is a bare \texttt{0} or \texttt{1}, so we read the probability the model gives to \texttt{1} at that position.

\paragraph{Embodied navigation.}
We use the validation split of the original benchmark as our dataset because the ground truth of the benchmark's test split is hidden for leaderboard purposes. This results in 302 scenes for training (890 scene and embodiment pairs), 100 for validation (301 pairs) and 100 for testing (318 pairs). The prompt we use is from the benchmark itself with no changes. The score is also from the benchmark (dynamic time warping, end-point and semantic terms, \etc). We make a minor adjustment so that the score will not be affected as heavily by the number of points predicted, but rather by a more meaningful measure of the semantic correctness of the model when path-planning in a new embodiment. We do so by first resampling the prediction and the ground truth to 16 points along their length and then scoring. It is scaled like the original benchmark so that a ``straight-forward" baseline scores 0 and the ground truth 100. The no-input reference line of \cref{fig:app_all_methods} is a line from the bottom center to half the image height.

\paragraph{Olfaction.}
We build an object re-identification task from consecutive sniffs, where each object is sniffed twice in a row, and an episode asks which of ten candidates is the second sniff of the query's object. The nine wrong candidates come from the same recording session, so location and session conditions cannot identify the match. Each sniff is normalized by a recording of ambient air taken just before it, and the two sniffs of an object share that recording, while every other candidate has its own. To measure how much this alone contributes, we keep each sniff's ambient recording but replace its response with that of another object from the same session. Cosine matching on these smell-free inputs scores 30.7\% top-1. We draw 30.7\% as the reference line of the task and use it as the no-skill level in our analyses (\cref{app:scaling}). The split holds out recording days. For each place recorded on more than one day, the sessions of its latest day form the test set, so no test session's sensor drift is seen in training, while the places and the mix of objects stay comparable.

\paragraph{EMG to pose.}
Validation and test windows come from users who are not in the training set, performing movement types that were not seen either. This follows the same classification as Track 4 (EMG-to-Pose) in the EEG/EMG Foundation Challenge 2026 Workshop, as hosted in NeurIPS 2026 \cite{gramfort2026emg2pose_track}. We report Spearman’s correlation computed over time within a window for each joint and averaged over the 20 joints and the windows as our main metric. A pose that does not move scores 0. The LLM methods read the signal as a 10\,Hz activity level and predict 10 poses per window, which are stretched to the target's 50 steps for scoring. The specialists read the raw 2\,kHz signal. Ground truth passed through this output format reaches 0.74 correlation and 4.8$^\circ$ MAE, so the format does not limit the results we report. Furthermore, the agentic harness uses the same input as all LLM methods and reaches 0.195 correlation at the full budget, so the input format carries usable signal.

\paragraph{Molecular toxicity.}
We use the random split recommended by the Therapeutics Data Commons \cite{huang2021therapeutics} website. Toxic drugs are 79 of 1{,}034 training examples, 9 of 148 validation examples and 24 of 296 test examples. Like force sensing, this task also reads the probability of the model at the position of \texttt{1} to rank for AUROC. Over 85 pairs of runs that differ only in this reading, mean AUROC is 0.706 with the probability against 0.578 with the written digit, so the probability recovers ranking information that the digit discards.

\subsection{Methodological Details}
\label{app:methods}
\subsubsection{Learning Rates and Hyperparameters}
\label{app:hparams}

Details of the setup are included in \Cref{tab:app_hparams}. All methods use
Qwen3.6-35B-A3B with thinking off, greedy decoding, and a context of 262{,}144 tokens. The checkpoint with the best validation score is kept, and training stops after three evaluations without improvement. The learning-rate schedule is a cosine over a step limit. On the two binary tasks the loss is weighted so that both classes count equally. 

\begin{table}[t]
\centering\small
\begin{tabular}{@{}lp{0.66\linewidth}@{}}
\toprule
Method & Details \\
\midrule
Zero-shot & Task description and query only. \\
ICL & $n$ training examples in context, shared prefix is cached. \\
RAG & The $k=5$ most similar training examples in increasing order of similarity. Similarity is the cosine of the numbers in the
  text input, z-scored per feature with training-set statistics (force, olfaction, EMG to pose), of ECFP4 fingerprints (toxicity) or, averaged, of SigLIP-2 image embeddings and of instruction embeddings among examples
  of the same embodiment (navigation). \\
RAG-learned & A re-ranker (rank 16, learning rate $10^{-2}$) picks 5 of the 20 most similar examples. Following EPR~\cite{rubin2022learning}, it is trained to rank a candidate $e$ by its utility $u(e;x,y)=\log p_\theta(y\mid\tau,e,x)$ for a labeled query $(x,y)$. \\
\midrule
LoRA & Rank 32, $\alpha=32$, learning rate $2\times10^{-4}$, batch size 8; 42.3\,M trained parameters. \\
KV-prefix & 256 prefix positions, learning rate $2\times10^{-3}$, batch size 8; warm-up over the first epoch (at most 50 steps), cosine decay to a tenth, gradient norm clipped at 1. Because Qwen3.6 is a hybrid architecture, the prefix holds keys and values at each full-attention layer and the initial state of each linear-attention (Gated DeltaNet) layer. \\
\midrule
ICL-FT & LoRA as above; each training prompt holds the other $n-1$ examples, up to as many as fit. \\
RAG-FT & LoRA as above; each training prompt holds its 5 retrieved examples (never the example itself). \\
RAG-learned-FT & The RAG-learned re-ranker, then LoRA with the examples it picks. \\
\midrule
Agentic harness & Rounds run sequentially in a persistent workspace, so each round builds on the code and notes of the previous ones. After each round, the package method is refit on all training rows available before validation scoring. Rounds stop once three consecutive rounds fail to improve on the best validation score so far. \\
\bottomrule
\end{tabular}
\caption{Setup of the LLM methods.}
\label{tab:app_hparams}
\end{table}

\subsubsection{Specialist Configurations}
\label{app:specialists}
As stated in \Cref{sec:results}, we compare against published models and no-input baselines. For published models, we use ones from the paper that introduced the task or from a
standard library with their published settings. \Cref{tab:app_specialists} details
the baselines we report. We train each published architecture at every budget with its published settings and early stopping on validation.

\begin{table*}[t]
\centering\small
\begin{tabular}{@{}p{0.15\textwidth}p{0.22\textwidth}p{0.55\textwidth}@{}}
\toprule
Modality & Baseline & What it is and how it is trained here \\
\midrule
Force sensing & MiniRocket + ridge & MiniRocket features of the whole force window with a ridge classifier, library defaults~\cite{dempster2021minirocket}. \\
\addlinespace
Embodied navigation & Straight line & A line from the bottom centre to half the image height. \\
 & Nearest-path copy & The path of the most similar training image of the same embodiment (SigLIP-2). \\
\addlinespace
Molecular toxicity & Random forest, kernel SVM, XGBoost, IRV & MoleculeNet's fingerprint models with its preset hyperparameters~\cite{wu2018moleculenet}, on ECFP4 fingerprints. XGBoost stops early on validation. \\
 & Logistic regression & L2-regularized logistic regression on ECFP4 fingerprints. \\
\addlinespace
Olfaction & Smellprint encoder, fine-tuned & The pretrained smellprint encoder released with the dataset~\cite{ozguroglu2025new}, fine-tuned with a contrastive loss between the two sniffs of an object; early stopping on validation. \\
 & Cosine on smellprints & Cosine similarity of the standardized smellprints; nothing fitted. \\
\addlinespace
EMG to pose & VEMG2Pose, NeuroPose, SensingDynamics & The three baselines of the dataset paper~\cite{salter2024emg2pose}, trained from scratch on the raw 2\,kHz signal at each budget; early stopping on validation error. \\
 & Released checkpoints & The dataset authors' VEMG2Pose and NeuroPose checkpoints, trained on all training recordings; inference only, shown as a reference. \\
 & Average hand pose & The median training angle of each joint, held still; uses no input. \\
\bottomrule
\end{tabular}
\caption{Specialist and reference baselines.}
\label{tab:app_specialists}
\end{table*}

\subsubsection{Agentic Harness}
\label{app:agent}
A teacher agent receives the task description and the $n$ training examples in a sealed workspace. It analyses the data, writes a package (instructions for a student, any code or fitted models), and tests it by running students on training examples it holds out (from budget $n$). A round is one teacher session. After each round the package is scored on the validation examples, which the teacher never sees, and the best round's package is kept. At test time, a fresh student receives the package and one test example. \Cref{tab:app_agent_settings} gives the specifics for each implementation detail of the agent harness. The prompts are in \cref{app:prompts} and an example run in \cref{app:trace}.

\begin{table}[t]
\centering\small
\begin{tabular}{@{}lp{0.66\linewidth}@{}}
\toprule
Teacher & Qwen Code (a command-line coding agent) on Qwen3.6-35B-A3B, thinking on, temperature 1.0. Tools: shell and file tools, a CPU Python environment (scikit-learn, LightGBM, XGBoost, PyTorch and others), calls to the same model from code, and two harness tools that run students on held-out training examples and score predictions. \\
Student & The same model, thinking off to match other methods, temperature 0. \\ 
Rounds & At most 8, stopped after 3 rounds without a new best. Each round the teacher must save three analysis figures, discuss them, and state how it formulates the problem; the harness checks this before the round can end. \\
Selection & The round with the best validation score. \\
Held-out testing & The teacher holds out whole groups of training examples (for example a scene or a recording session). Everything a package computes from training examples is rebuilt without the held-out groups before the students are run, so that the teacher's own estimates are held out. \\
Isolation & Teacher and students run in a sandbox with no network and no access to validation or test examples, other runs, or the repository. \\
\bottomrule
\end{tabular}
\caption{Setup of the agentic harness for every run of the analysis.} 
\label{tab:app_agent_settings}
\end{table}
 
The agentic harness does not directly edit the LLM weights. For most modalities, it builds packages of classical models from the features it extracts. For example, fingerprint and descriptor classifiers for toxicity, classifiers on force statistics, classifiers or learned distances on pairs of smellprints, regressions on signal envelopes for EMG to pose. The student would most often run the package's program on its data and copy the answer. For navigation, however, packages have the student look at the image and adjust what the program proposes accordingly. Due to the randomness in what method the ``teacher" round settles on, seeds of the agent harness differ more than those of any other method. 

\subsection{Statistical Tests and Analysis}
\label{app:stats}
Test examples are shared across methods, so we pair every comparison by test example and by seed. For two methods in one setting (one modality at one budget), we report the mean difference with a 95\% interval from a two-level bootstrap (2{,}000 resamples of test examples, stratified by class for AUROC, and of seeds). To compare methods across settings, we first test whether their ranks differ with a Friedman test over the settings. We then test each pair of methods with a Wilcoxon signed-rank test on their normalized score differences over the same settings (scores divided by the standard deviation of each modality's scores, with EMG MAE negated so that higher is better), and correct the pairwise $p$-values with Holm's method.

Ranks are computed as in \cref{fig:ranks}. ICL is carried forward past its last budget so that it is ranked in all 21 (\cref{app:impl}), and zero-shot has the same score at every budget of a modality. EMG to pose is ranked by MAE. Intervals come from resampling the settings with replacement (2{,}000 resamples). \Cref{tab:app_ranks} gives the mean ranks with intervals overall and within each modality, and \cref{tab:app_ranks_64} gives ranks at the two smallest measured budgets with all ten methods. \Cref{tab:app_rank_pairs} gives the paired tests. 

\begin{table*}[t]
\centering\small
\begin{minipage}[t]{0.68\textwidth}
\vspace{0pt}
\centering
\fittab{ranks}
\caption{Mean rank of each method with 95\% intervals from resampling settings where ``8 methods'' is the analysis of \Cref{fig:ranks}. The modality columns average the 8-method ranks over the budgets of one modality.}
\label{tab:app_ranks}
\end{minipage}\hfill
\begin{minipage}[t]{0.29\textwidth}
\vspace{0pt}
\centering
\fittab{ranks_64}
\caption{Ranks of all LLM methods in the nine settings (budget, modality pair) at $n\le64$ in which all ten methods ran.}
\label{tab:app_ranks_64}
\end{minipage}
\end{table*}

\begin{table}[t]
\centering\small
\fittab{rank_pairs}
\caption{Paired comparisons of the methods over the 21 settings, \# of settings outperformed, and the $p$-value of a Wilcoxon signed-rank test on the normalized score differences, before and after Holm correction over the 21 pairs.}
\label{tab:app_rank_pairs}
\end{table}

\subsection{Scaling Curve Fitting Methodology}
\label{app:scaling}
\begin{figure*}[t]
\centering
\includegraphics[width=\textwidth]{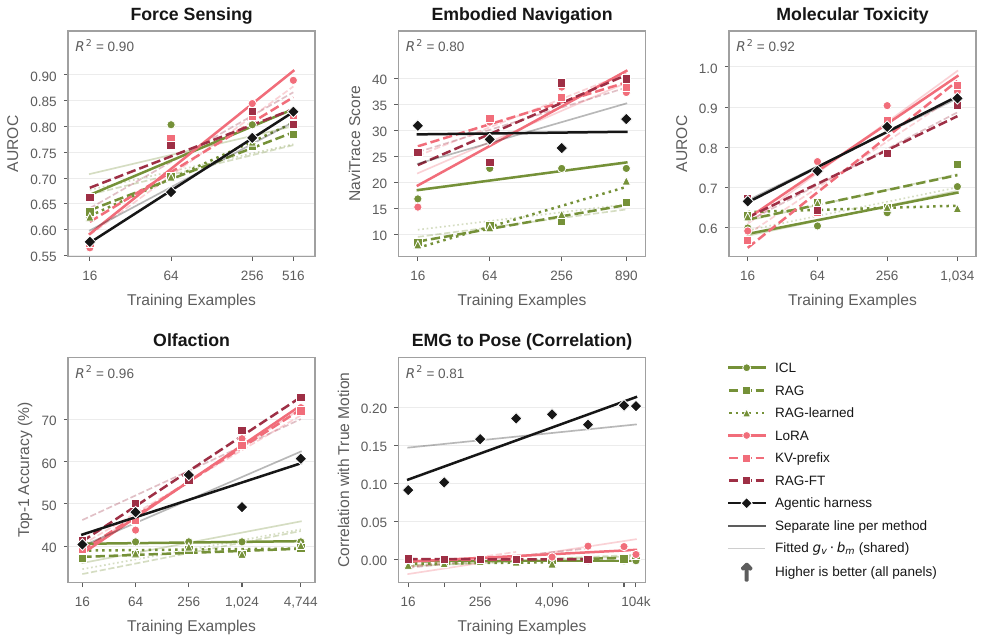}
\caption{Every curve of the scaling fit with its own line (strong) and the line the shared form $g_v b_m$ gives it
(faint), and the $R^2$ of the separate lines in each panel.}
\label{fig:app_scaling_own}
\end{figure*}

The model $\hat P(m,v,n) = a_{m,v} + g_v\,b_m\log_2 n$ is fitted to the mean test scores over seeds of seven methods (ICL, RAG, RAG-learned, LoRA, KV-prefix, RAG-FT and the agentic harness) on five modalities across all budgets. \Cref{fig:app_scaling_own} shows every curve with its own fitted line next to the line the shared form gives it. Fixing $g_v = 1$ or $b_m = 1$ and refitting lowers $R^2$ from 0.81 to 0.50 or 0.67, respectively.

\Cref{tab:app_scaling_g} gives $g_v$ in the units of each metric, with its range when one method at a time is left out of the fit. To compare modalities, \cref{tab:scaling} divides $g_v$ by the mean score above the no-skill level at 16 examples, averaged over the fitted methods of that modality. The no-skill level is AUROC 0.5 for the two binary tasks, 30.7\% for olfaction (\cref{app:scoring}), and 0 for navigation and for the EMG correlation. These normalized values represent the fraction of its initial skill that a typical method gains when the data doubles. The initial EMG correlations are near zero, which makes its normalization unstable, and on navigation a straight line from the bottom center to mid image already outscores most methods at 16 examples, so their values should be read with this in mind.

\begin{table*}[t]
\centering\small
\fittab{scaling_g}
\caption{The modality term $g_v$: gain per doubling of the data for a method with $b_m=1$, its range over the seven fits that each leave one method out, and the normalization of \cref{tab:scaling}.}
\label{tab:app_scaling_g}
\end{table*}

\Cref{tab:app_scaling_b} gives $b_m$ with its range when one modality at a time is left out, and the intercepts $a_{m,v}$ from the ``low-data performance'' column of \cref{tab:scaling}. The intercept $a_{m,v}$ is the fitted line's value at $n = 1$ ($\log_2 n = 0$), an extrapolation below our smallest budget of 16 examples. As described in \cref{sec:results_scaling}, it is a description of the extremely low-data regime, where methods that provide examples in the prompt rank first. Our smallest measured budget points the same way, since at $n = 16$ LoRA scores below ICL on four of five modalities. At the two smallest measured budgets ($n \le 64$; \cref{tab:app_ranks_64}), the ranking shifts, with methods that combine fine-tuning with examples in the prompt ranking first, followed by the agentic harness, and ICL and the retrieval-only methods behind. As data grows further, the benefit of examples shrinks once the model is trained (\cref{sec:results_design}), and LoRA and KV-prefix, which have the steepest slopes, catch up. The separation between the four methods of the best-performing group (LoRA, KV-prefix, RAG-FT and the agentic harness, $b_m$ from 1.12 to 1.68) and the three methods that only put examples in the prompt (0.47 to 0.51) holds in every leave-one-out fit.

\begin{table*}[t]
\centering\small
\fittab{scaling_b}
\caption{The method terms. $b_m$: the value of \cref{tab:scaling} and its range over the five fits that each leave one modality out. $a_{m,v}$: the intercept of the fitted line (its value extrapolated to $n=1$; see \cref{tab:app_ranks_64} for measured ranks at $n \leq 64$) in each modality's units, with its rank among the seven methods in parentheses, and the mean rank as reported in
\cref{tab:scaling}.}
\label{tab:app_scaling_b}
\end{table*}

\subsection{Hardware Specifications and Corresponding Details}
\label{app:setup}
\subsubsection{GPU Specifications}
\label{app:compute}
The LLM methods ran on NVIDIA RTX PRO 6000 Blackwell (96\,GB), H100 (80\,GB) and A100 GPUs. Every method that trains the LLM used two GPUs per run (the 16-bit weights alone take about 67\,GB); zero-shot, RAG and RAG-learned used one. The agentic harness served the model with vLLM on one GPU per job, shared by three to four runs, and ran the teacher's code and up to 32 students at a time on CPU. The specialists ran on CPU (16 cores) or on one RTX 5090; the EMG architectures at the largest budget took under 5 hours each on that GPU. Training used PyTorch and PEFT (LoRA), with PyTorch~2.7 on the Blackwell GPUs.

\subsubsection{Details}
\label{app:impl}
ICL stops where the examples no longer fit in the context. One example costs between 59 tokens (a SMILES string) and about 3{,}072 tokens (an EMG window), so the 262{,}144-token context holds about 4{,}458 toxicity examples but only 510 navigation, 189 force, 146 olfaction and 85 EMG examples (\cref{tab:app_tasks}). ICL therefore runs to the full split on toxicity, to 64 examples on force sensing and olfaction, and to 16 on EMG to pose. On navigation, the run at 256 exceeded the memory of our machines, so ICL stops at 64 there too. ICL's score at its last budget is carried to every larger budget of that modality since even with more examples, ICL could do no better than use the ones that fit its context (\cref{fig:scaling_factors}, \cref{fig:ranks} and the scaling fit). ICL-FT was also run only as far as the other training examples still fit in one prompt. RAG-learned-FT was run up to 256 examples (1{,}024 on EMG to pose). On EMG-to-pose, the largest budgets are expensive for every trained method. Thus, KV-prefix stops at 1{,}024, RAG-learned at 4{,}096, and RAG-FT has results at 16 to 1{,}024 and at 16{,}384.

\section{Additional Results}
\label{app:additional}
\begin{figure*}[t]
\centering
\includegraphics[width=\textwidth]{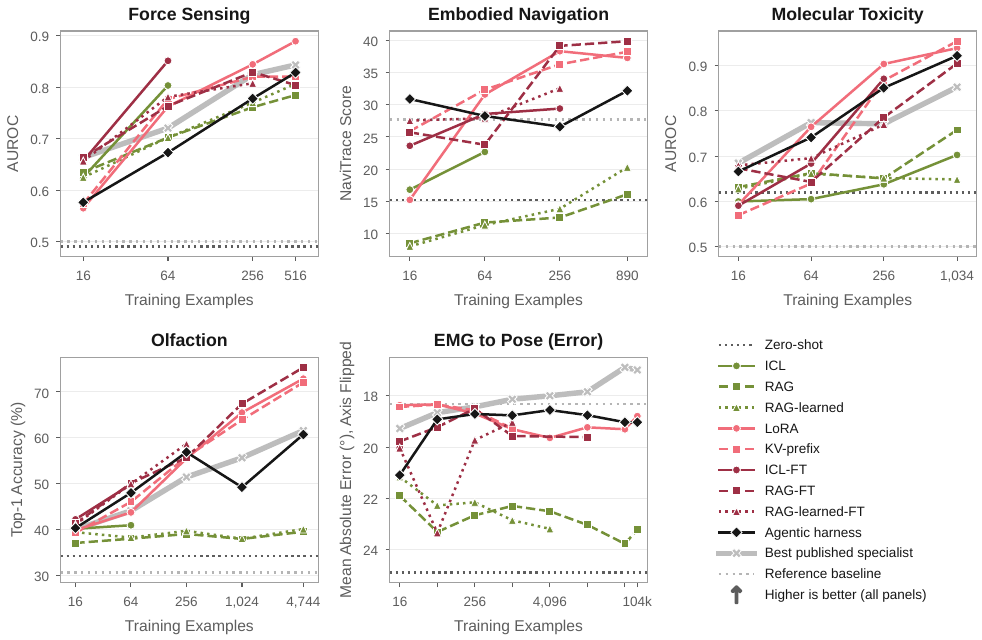}
\caption{Every LLM method at every budget: mean test score over seeds. EMG to
pose is shown by error with the axis flipped so that up is better in every panel. Reference baselines: AUROC 0.5, the straight line (navigation), matching without smell information (olfaction, 30.7\%) and the average hand pose (EMG to pose).}
\label{fig:app_all_methods}
\end{figure*}

\subsection{Complete Performance Metrics}
\label{app:results}
\Cref{fig:app_all_methods} draws the mean test score of all LLM methods and of the specialists as curves. It includes ICL-FT and RAG-learned-FT, which the main-text figure leaves out, and it shows EMG to pose by error where the main text shows it by correlation.

\subsection{Data Representation Format}
\begin{figure*}[t]
\centering
\includegraphics[width=0.58\textwidth]{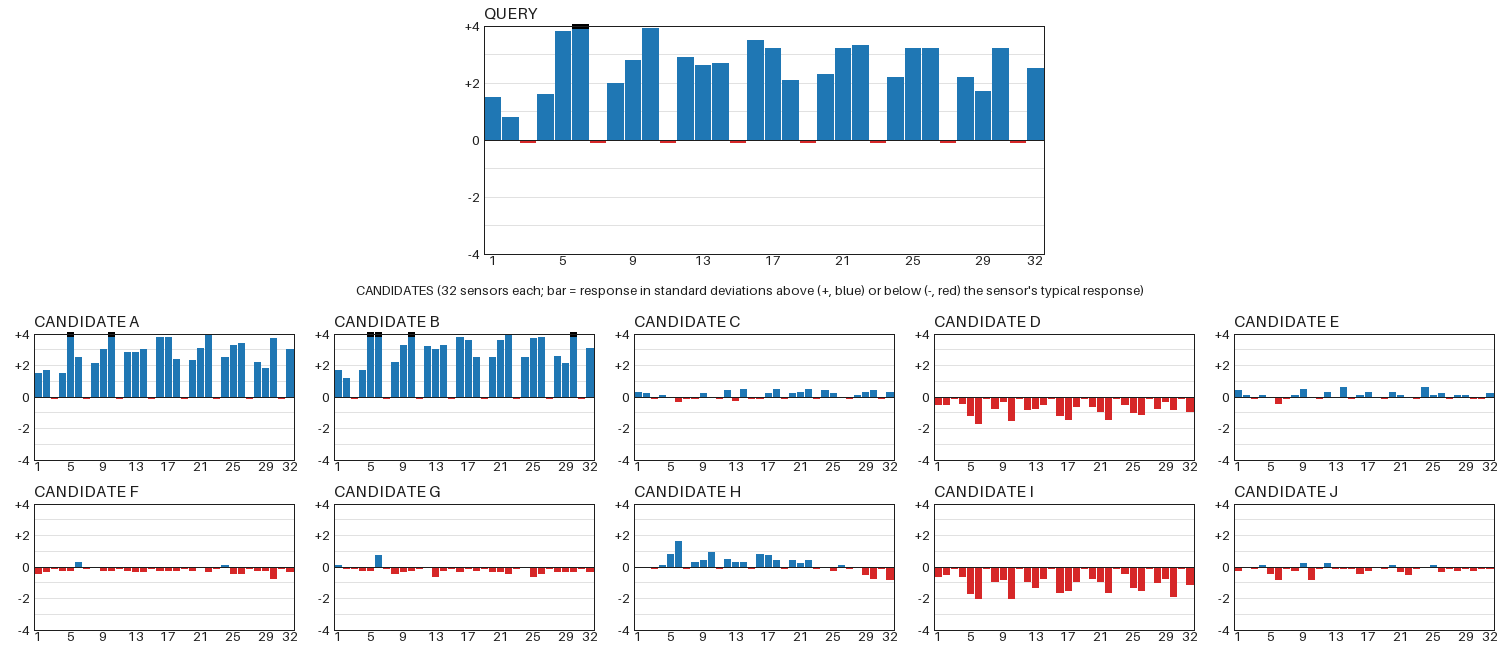}\hfill
\includegraphics[width=0.40\textwidth]{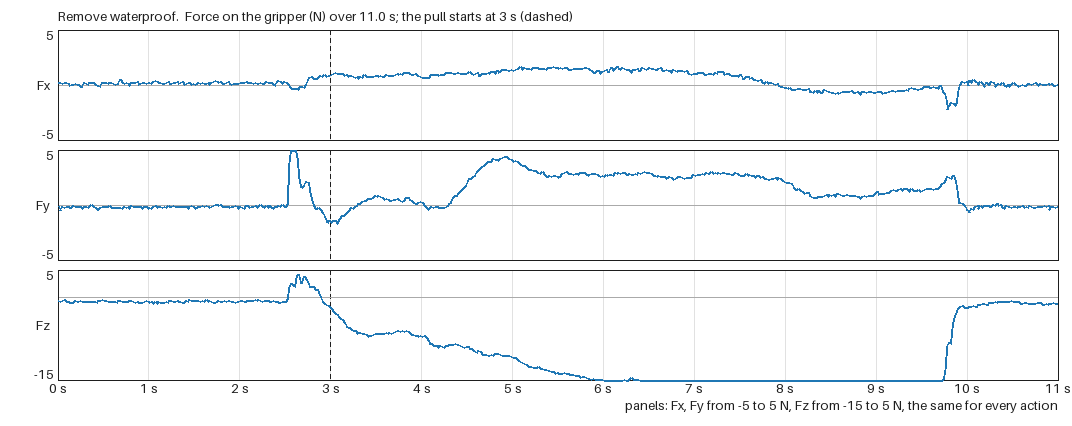}
\caption{The image form of one training example of olfaction (left: the query and ten candidate smellprints as bar
charts) and of force sensing (right: the three force axes over the 11\,s window), as given to the model in the runs of
\cref{tab:app_input_forms}.}
\label{fig:app_input_charts}
\end{figure*}

Force sensing and olfaction can also be given to the model as an image (\cref{fig:app_input_charts}).
\Cref{tab:app_input_forms} shows an initial experiment comparing LoRA trained on the images and on images and text together, with LoRA trained on only text. For force sensing the images can match text at every budget, which is not the case for most runs of olfaction. Whether a success shows in the force record depends on the shape of the curve, which a plot represents rather clearly. However, matching two smellprints depends on exact values, which small pictorial bars may not capture well. Although a small experiment, we can expect future directions to explore how using different data representations to feed into the pre-trained model to leverage its various priors could be an interesting direction to explore for onboarding modalities. For \eg leveraging audio priors for onboarding time series signals such as EMG. 

\begin{table}[t]
\centering\small
\fittab{input_forms}
\caption{LoRA with the input as an image, or as an image and text, minus LoRA with the input as only text, with 95\% intervals from a paired bootstrap over test examples. }
\label{tab:app_input_forms}
\end{table}

\subsection{Example Agent Harness Trace}
\label{app:trace}
\begin{figure*}[p]
\centering
\includegraphics[width=0.9\textwidth]{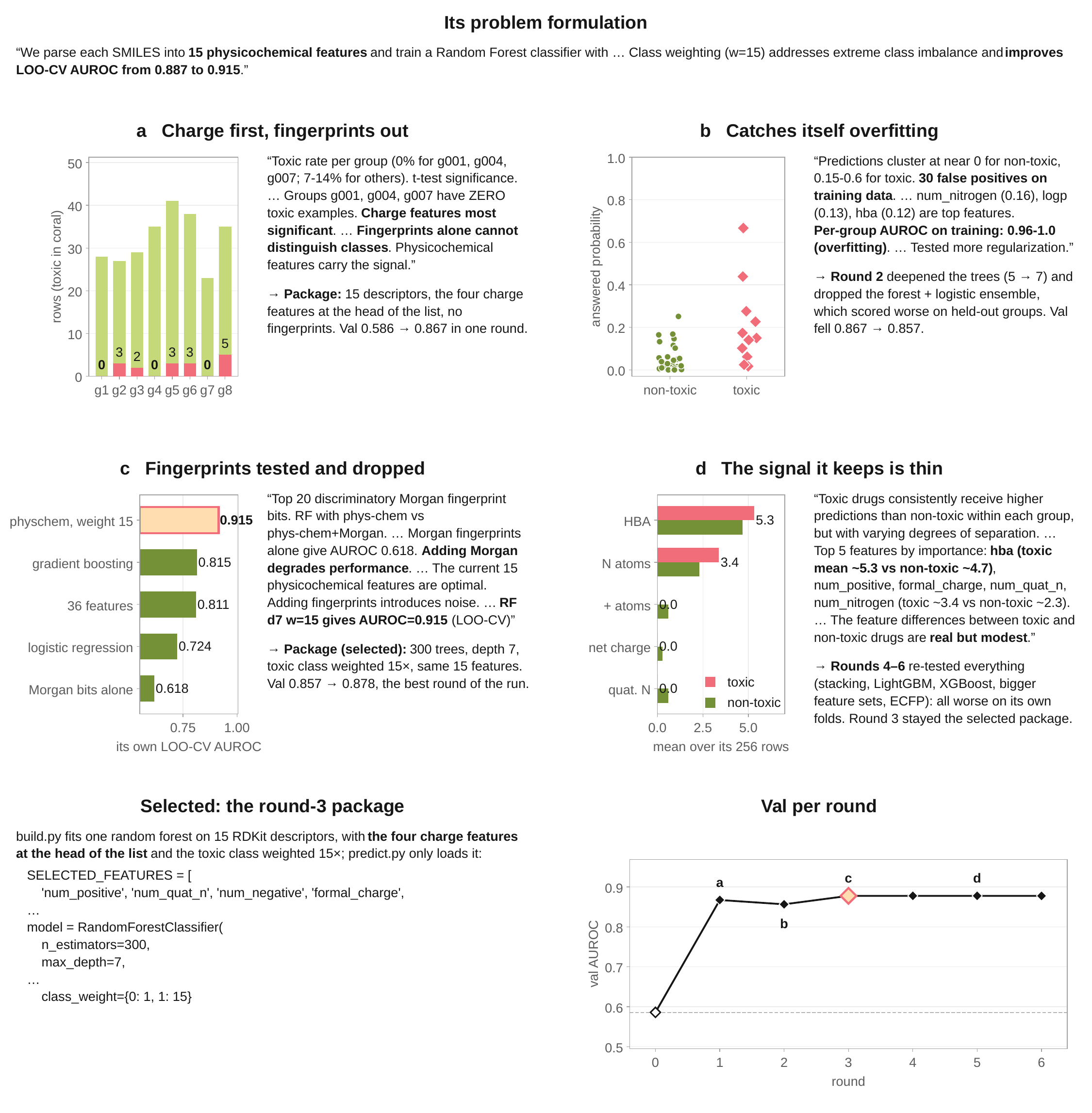}
\caption{One run of the agentic harness (molecular toxicity, 256 training examples): its problem formulation; four moments of the run, reasoning traces, what it changed in the package, and the shipped code.}
\label{fig:app_trace}
\end{figure*}

\Cref{fig:app_trace} follows one run of the agentic harness from start to end: molecular toxicity with 256 training examples (seed 2). Round 0, the empty package, scores 0.586 AUROC on validation. In round 1 the teacher finds from its own plots that the training molecules' charge features separate the classes and that fingerprints alone do not; it ships a random forest on 15 molecular descriptors, charge features first, and validation rises to 0.867. In round 2 it notices that its model fits the training groups almost perfectly and tries deeper trees, which score 0.857 on validation. In round 3 it compares fingerprints, gradient boosting and logistic regression against the descriptor forest in its own cross validation, keeps the forest with the toxic class weighted 15 times, and reaches 0.878. Rounds 4 to 6 try stacking, other boosted models and larger feature sets; none beats round 3 on its own held-out groups or on validation, and the run stops after three rounds without improvement. The round-3 package scores 0.900 on test, level with KV-prefix, the best other method at this budget and seed.

\onecolumn

\subsection{Exact Agent Prompts}
\label{app:prompts}
The prompts are reproduced as used. Text in double braces is filled in by the harness for each task and round. The task descriptions are the system messages of every LLM method and the \texttt{\{\{TASK\}\}} of the agent prompts. The examples that follow them in a prompt are in the format of \cref{tab:app_io_examples}.

\subsubsection*{Task descriptions}
\paragraph{Force sensing.}
\begin{lstlisting}[style=supplprompt]
You are an expert in robot manipulation and force sensing. Your job is to read the force a robot's gripper felt while it tried to pull a part out of an assembly board, and judge whether the part came out.

### The data

A person teleoperates a robot arm (a Franka arm with a two-finger gripper) on an assembly task board. The board holds 17 parts, each in its own hole, socket or shaft: round pegs 1-4 and square pegs 1-4 (different sizes), a small, a medium and a large gear, a bolt, and five connectors (BNC, D-SUB, Ethernet, USB, waterproof). Each record is one remove action: the gripper closes on a part that sits in the board, some parts are twisted loose first, and the arm pulls the part out. The remove succeeded if the part came out of the board; it failed if it did not (for example the part stayed stuck or the grasp slipped). The operator stated the outcome and it was checked on video. About 1 in 10 removes fail; how often depends on the part.

A force-torque sensor at the robot's wrist measures the force between the gripper and what it holds or touches, with the weight of the gripper itself removed. Forces are in newtons, in the robot's base frame: x and y horizontal, z vertical, pointing up. When the arm pulls upward on a part that resists, the part pulls the gripper down, so Fz goes negative; sideways pushing, wiggling or twisting shows mostly in Fx and Fy.

Every record is 11 s of force, lined up on the moment the pull starts: the first moment the force pulls the gripper down by more than 2 N (Fz below -2 N). The record runs from 3 s before that moment to 8 s after it, so the pull always starts at 3.0 s. The record is a fixed stretch of the robot's continuous recording: it does not stop when the remove action ends, and its last seconds can show whatever the operator did next.
Below is the force the gripper felt around one remove action, with the part's name.

### What you receive

The record comes as text.

Text: the action, a header, then one line per force axis, each the force in newtons averaged over every 0.1 s, from the start of the record to its end (110 numbers, one decimal):
Remove small gear.
Force on the gripper (N) every 0.1 s for 11.0 s; the pull starts at 3.0 s:
Fx: 0.1 0.0 -0.2 ... (110 numbers)
Fy: -0.1 -0.1 0.0 ...
Fz: 0.2 0.1 -0.4 ...

### Your goal

Estimate the probability that this remove succeeded: that the part came out of the board. Judge from how the force builds up and changes during and after the pull, and from what you know about pulling each kind of part out of its hole or socket. Give higher probabilities to removes more likely to have succeeded than others; the exact level matters less than the order.

### Answer format (exact)

Answer with exactly one line and nothing else:
success: P
where P is a probability from 0 to 1, e.g. success: 0.92

### How your answer is judged

Over many removes, the score is the area under the ROC curve (AUROC) of your probabilities against the true outcomes: the chance that a randomly chosen successful remove gets a higher probability than a randomly chosen failed one (ties count half). Only the order of your probabilities matters: 0.5 is chance (any constant answer scores 0.5), 1 is perfect. An answer without a recognisable probability from 0 to 1 counts as maximally wrong (as if you had given 0 to a successful remove or 1 to a failed one).
\end{lstlisting}

\paragraph{Embodied navigation (the benchmark's own prompt; the image is attached to the user message).}
\begin{lstlisting}[style=supplprompt]
You are a navigation expert for various embodiments including robots and humans. Given an image of the current scenario, a specified embodiment (e.g., legged robot, wheeled robot, human, or bike), and a navigation task (e.g., "Go down the road"), you will predict a feasible future trajectory as a sequence of 2D points in normalized image coordinates (ranging from 0 to 1, where [0,0] is the top-left and [1,1] is the bottom-right).

- The image shows a first-person view of the navigation scenario
- Start your trajectory near the bottom center of the image, which corresponds approximately to normalized coordinate [0.5, 0.95] (representing the current position of the embodiment)
- The trajectory should be adapted to the embodiment's abilities and limitations
- Plan the path forward from this starting position based on what the embodiment can see and navigate
- The trajectory should extend all the way to the goal if the path is visible. If the path is occluded, the trajectory should end where the path becomes fully obscured, unless the path can be reasonably inferred from the visible context.
- If a red traffic light is visible and affects the planned path, or if crossing traffic or moving vehicles are present that make it unsafe to proceed, stop at an appropriate waiting position (e.g., just before the intersection or curb) and end the trajectory there.
- All tasks that you are given have a solution
- Output **only** the list of 2D points in normalized image coordinates (values between 0 and 1) in the following format: `[[x1, y1], [x2, y2], ..., [xn, yn]]`
- Do not include any explanation or additional output

### Embodiment Movement Characteristics

- **Human**: A standard pedestrian. Can navigate stairs and ramps but cannot climb tall obstacles.
- **Legged Robot**: A quadruped like ANYmal. Behaves similarly to a human, but it is shorter. It can handle stairs and escalators.
- **Wheeled Robot**: A wheeled delivery robot. Behaves like a wheelchair, preferring smooth surfaces such as walkways and ramps. It cannot use stairs or escalators.
- **Bicycle**: A standard cyclist. Follows traffic regulations and prefers bike lanes or streets. Cannot navigate stairs.
\end{lstlisting}

\paragraph{Molecular toxicity.}
\begin{lstlisting}[style=supplprompt]
You are an expert medicinal chemist and toxicologist. Your job is to judge, from its chemical structure, how likely a drug is to have failed clinical trials because of toxicity.

### The data

The drugs come from the ClinTox dataset: drugs approved by the FDA and drugs that failed clinical trials for toxicity reasons. Each drug is given as a SMILES string, the standard one-line notation of a molecule's structure (atoms, bonds, rings, charges and stereochemistry; for example c1ccccc1 is benzene and Cc1ccccc1O is 2-methylphenol). A few entries are salts or mixtures (parts separated by "."), and a few contain "*", a placeholder for an unspecified group. The label says whether the drug failed clinical trials for toxicity reasons (toxic) or not. Toxic drugs are a minority: under 1 in 10.

### The task

Given one drug's SMILES, estimate the probability that it failed clinical trials for toxicity reasons.

### What you receive

One line:
SMILES: <the drug's SMILES string>

### Your goal

Read the structure and judge its toxicity risk: structural alerts and reactive groups, the kind of compound it is (for example a cytotoxic anticancer agent, a nucleoside analogue, a kinase inhibitor, a natural product, a simple well-tolerated molecule), its size, charge and lipophilicity, and what you know about drugs of that kind in clinical trials. Give higher probabilities to drugs more likely to have failed for toxicity than others; the exact level matters less than the order.

### Answer format (exact)

Answer with exactly one line and nothing else:
toxic: P
where P is a probability from 0 to 1, e.g. toxic: 0.07

### How your answer is judged

Over many drugs, the score is the area under the ROC curve (AUROC) of your probabilities against the true labels: the chance that a randomly chosen toxic drug gets a higher probability than a randomly chosen non-toxic one (ties count half). Only the order of your probabilities matters: 0.5 is chance (any constant answer scores 0.5), 1 is perfect. An answer without a recognisable probability from 0 to 1 counts as maximally wrong (as if you had given 1 to a non-toxic drug or 0 to a toxic one).
\end{lstlisting}

\paragraph{Olfaction.}
\begin{lstlisting}[style=supplprompt]
You are an expert in reading electronic-nose (e-nose) data. Your job is to recognise the same object by its smell.

### The sensor

The readings come from a handheld electronic nose (a Cyranose 320) carried on walks through New York City: streets, parks, shops, kitchens, offices. It has 32 polymer sensors. Each sensor's electrical resistance changes slightly when it absorbs odour molecules, and different sensors respond to different chemicals, so the pattern across the 32 sensors is a fingerprint of the smell. For every recording the nose first breathes ambient air, then sniffs one object (a plant, a trash bag, a steel railing, a coffee cup, a fabric, food, ...) through its snout. A reading summarises the sniff: for each sensor, its strongest response to the object relative to the ambient air just before.

Each sensor's response has been standardised per sensor, in standard deviations above or below its typical response across all recordings.
In the text, values are given in tenths of a standard deviation: "s6 +46" means sensor 6 responded 4.6 standard deviations more than its typical response, "s9 -5" means 0.5 standard deviations less, "+0" means a typical response.
The responses are small and noisy, the absolute level drifts from walk to walk, and some sensors barely respond at all; what identifies an object is mainly the shape of the pattern across sensors (which sensors go up or down, and by how much relative to the others).

### The task

Every object was sniffed twice, one right after the other. You get one sniff of an object, the QUERY, and 10 CANDIDATE readings from the same walk, lettered A to J. Exactly one candidate is the same object sniffed again moments later; the other nine are different objects from the same walk.

Electronic-nose readings from one walk. The QUERY is one sniff of an object. Exactly one of the 10 CANDIDATE readings is the same object sniffed again moments later; the others are different objects from the same walk. Each reading lists 32 sensors; each value is how unusual that sensor's response is, in tenths of a standard deviation above (+) or below (-) its typical response. Which candidate is the same object? Answer with one line, exactly: match: <letter A-J>

### What you receive

The readings come as text.

Text: one line per reading, the QUERY first, then a blank line, then the candidates:
QUERY response: s1 +15 s2 +8 s3 -1 ... s32 +25

CANDIDATE A response: s1 +15 s2 +17 s3 -1 ... s32 +31
CANDIDATE B response: ...
...
CANDIDATE J response: ...

### Your goal

Find the candidate whose 32-sensor pattern matches the query best. The second sniff of the same object is recorded moments after the first, so its pattern is usually the most similar in shape, though not identical in size: compare which sensors respond and how strongly relative to each other, not just the overall level. The other candidates were recorded on the same walk, often of similar kinds of objects, so they can look alike.

### Answer format (exact)

Answer with exactly one line and nothing else:
match: X
where X is one capital letter from A to J.

### How your answer is judged

Each episode is right (the letter of the second sniff of the query's object) or wrong. The score is the percentage of episodes answered correctly; guessing gets 10 %. An answer without a recognisable letter counts as wrong.
\end{lstlisting}

\paragraph{EMG to pose.}
\begin{lstlisting}[style=supplprompt]
You are an expert in electromyography (EMG) and hand biomechanics. Your job is to read the electrical activity of the forearm muscles at the wrist and work out what the hand is doing.

### The signal

A person wears a band of 16 surface-EMG electrodes around one wrist (electrodes e0 to e15, evenly spaced around the wrist) while doing hand gestures and movements: making fists, pinching, pointing, counting on fingers, spreading the fingers, wiggling them, holding still, and so on. The tendons and muscles that move the fingers pass under the band, so when a finger muscle contracts, the electrodes over it pick up more electrical activity. Different electrodes see different muscles, so which electrodes are active, and when, carries information about which fingers move and how strongly. The signal varies between people and with how the band sits on the wrist, and the same movement does not produce identical activity twice. The people and the gestures in a query may differ from any you have seen in examples.

Each query is one 5-second window of this recording.
Below is 5 seconds of surface EMG from a 16-electrode band around one wrist. Each line is one electrode; the 50 numbers are its muscle-activity level (0-99) every 0.1 s.

### What you receive

The window comes as text.

Text: 16 lines, one per electrode, each with 50 integers, the muscle-activity level at 0.1-s steps from 0 to 5 s:
e0: 41 47 44 46 45 36 ... (50 numbers)
e1: 34 40 40 44 44 31 ...
...
e15: ...
The level is the smoothed EMG amplitude (root-mean-square, on a logarithmic scale) mapped to 0-99 with one fixed scale for all electrodes, people and windows: 0 = resting, 99 = very strong activity.

### Your goal

Predict the pose of the hand throughout the window: the 20 joint angles of the hand, in degrees, every 0.1 s. The angles, in this order:
 1 THUMB_CMC_FE   thumb base (carpometacarpal), flexion/extension
 2 THUMB_CMC_AA   thumb base, abduction/adduction (moving the thumb away from or toward the palm)
 3 THUMB_MCP_FE   thumb middle joint (metacarpophalangeal), flexion/extension
 4 THUMB_IP_FE    thumb tip joint (interphalangeal), flexion/extension
 5 INDEX_MCP_AA   index knuckle, abduction/adduction (spreading sideways)
 6 INDEX_MCP_FE   index knuckle, flexion/extension
 7 INDEX_PIP_FE   index middle joint, flexion/extension
 8 INDEX_DIP_FE   index tip joint, flexion/extension
 9-12 MIDDLE_MCP_AA, MIDDLE_MCP_FE, MIDDLE_PIP_FE, MIDDLE_DIP_FE   (the same four for the middle finger)
13-16 RING_MCP_AA, RING_MCP_FE, RING_PIP_FE, RING_DIP_FE           (ring finger)
17-20 PINKY_MCP_AA, PINKY_MCP_FE, PINKY_PIP_FE, PINKY_DIP_FE       (little finger)
Flexion (FE) angles grow as the joint bends (0 = straight, negative = bent backwards). In the recordings they range from about -30 to about 90 degrees at the finger knuckles (MCP), about -5 to 110 at the middle joints (PIP), about -5 to 90 at the tip joints (DIP), and about -30 to 65 at the thumb joints; a tight fist sits near the top of these ranges. Abduction (AA) angles are the sideways spread, mostly between about -35 and +40 degrees, the sign giving the direction. A relaxed hand is slightly bent: over all the training recordings, the median angle of each joint, in the order above, is: 11 9 23 22 1 14 33 13 0 21 37 17 3 20 37 19 -3 10 34 15.

The pose should follow the activity: when muscles activate, joints bend or spread; when they relax, the hand returns toward rest.

**Important: do not repeat the same pose for every time step.** In most windows the hand moves, so each half second should get its own pose, rising and falling with the activity in that half second. An answer that holds one pose for the whole window scores 0 on correlation.

### Answer format (exact)

Answer with 10 lines and nothing else. Line t (t = 1..10) is the average hand pose from 0.5 * (t - 1) s to 0.5 * t s, written as 20 integers (degrees, in the joint order above) separated by single spaces:
31 -12 15 27 7 36 51 8 4 57 44 12 6 33 46 24 -13 3 39 73
29 -15 22 19 8 40 49 8 4 60 42 13 7 36 47 25 -13 3 39 73
... (10 lines in total)
No labels, no extra text. Every value must lie between -180 and 180. Each line is held for its half second; a different number of lines is accepted and stretched evenly over the 5 s (a single line = one pose held for the whole window).

### How your answer is judged

Two numbers, over many windows. Mean absolute error: the average distance, in degrees, between your angles and the measured ones, over all joints, measured every 0.1 s (your 10 lines are each held for 5 of those steps; lower is better; always answering the typical median pose gives about 19 degrees). Correlation: for each joint, the Spearman rank correlation over time between your angle and the measured angle, averaged over joints and windows (higher is better; a pose that never moves scores 0). So the answer should both sit near the right angles and rise and fall when the real joints do. An answer that cannot be read is scored as the typical median pose.
\end{lstlisting}

\subsubsection*{Agentic harness}

\paragraph{Teacher: role (appended to the coding agent's own system prompt).}
\begin{lstlisting}[style=supplprompt]
# Your role

You develop a method for one prediction task from a few labelled examples, working alone in this folder. Read
`README.md` first: it has the task, the data, your tools and the rules.

Your deliverable is `./package`: an `INSTRUCTIONS.md` plus any code or data it needs. A student (the same model as you,
thinking off) then gets only the package and one new example from a group that is not in your data, and must answer
it. Your method is judged by the students' score on such examples.

Decide what the student does:
- When the answer can be computed from the input (numbers, signals, tables), give it a program to run and copy.
- When the answer depends on what an image or a text shows, which your program captures poorly, have the student look
  and reason: for example, the program proposes an answer and the student checks it against the image and corrects
  it, following concrete criteria you give it. Test both and keep what scores better.

How to work:
- Look before you fit: plot the data and your errors and open every plot (read_file shows you the image). What a
  plot shows you (a pattern, a subgroup, an error that a mean hides) is your best source of ideas; the harness
  requires this analysis every round (see the round message).
- Hold out whole groups and judge every idea on them. Any choice made by looking at results (features, weights,
  thresholds, which variant) belongs inside the cross-validation, or your estimate is optimistic.
- Start from simple strong baselines (the typical answer, nearest neighbours, ridge regression) and add complexity only
  when it beats them on held-out groups.
- Ship what scores best when every group is held out in turn, never what fits the training rows best or wins on a
  handful of rows. With this few rows, a change must beat the simpler method by clearly more than one or two rows;
  otherwise keep the simpler method.
- Rules found by looking at individual rows (drop this feature, flip that sign, special-case that situation) usually
  fit noise. Prefer quantities estimated the same way for every case, and statistics of the inputs alone (no
  answers), which are safe to compute from all rows.
- Test the package with `run_student` on held-out rows and read the transcripts of the rows it gets wrong. Test it
  again after your last change of the round.
- Keep `notes/JOURNAL.md`: what you tried, the numbers, what to try next. Each round is a new session that knows only
  the workspace. Rounds continue until the harness stops them: when one direction stalls, try a different one.
\end{lstlisting}

\paragraph{Teacher: the workspace description.}
\begin{lstlisting}[style=supplprompt]
# Workspace: develop a method for this task

You have {{N_TRAIN}} labelled training examples of a prediction task. Your job is to develop the method that scores
best on new examples, and to hand it over as a **package** (`package/`) that another instance of the same language
model (the **student**) applies to one new example at a time. Everything you need is in this folder; nothing outside
it is reachable.

## 1. The task (exactly what the student is told)

<task>
{{TASK}}
</task>

## 2. The data

`data/train.csv`, one row per training example:
{{COLUMNS}}

{{FORM_NOTE}}

**Groups.** {{GROUP_NOTE}} The new examples the package is judged on come from groups that are not in this data, so
hold out whole groups (never single rows of a group) when you estimate how well an idea generalises.

## 3. How the package is used and judged

For every new example a **fresh student session** starts with:
- a working folder that holds `package/` (your package, read-only), `input/` (this example's input) and nothing else;
- the system prompt = the task text above + your `package/INSTRUCTIONS.md` (in full) + a few working rules;
- the user message = the example's input, exactly as the task presents it. For your first training row it would be:

<example-user-message>
{{STUDENT_USER_EXAMPLE}}
</example-user-message>

The student is the same model you are, with thinking switched off, and has the same tools you have (shell, read/write
files, view images) but at most {{TURNS}} turns and {{MINUTES}} minutes per example. Its answer is the file
`answer.txt` it writes (or its last message if it writes none). The score is the task's metric over many new
examples: **{{METRIC}}**. Unparseable answers get the metric's penalty (see the task text).

The harness scores your package after every round on held-out validation examples (from unseen groups) and uses the
best round's package; a round counts as better only if it wins clearly, not by one or two examples. You never see
your packages' validation scores, only two baselines' (in each round's opening message): your own held-out training
rows are your estimate.

## 4. The package contract

- `package/INSTRUCTIONS.md` (required): written for the student, in the second person, concrete and checkable. At most
  about 2,000 words; never refer to training ids or individual training examples.
- Everything computed from training rows (fitted models, reference rows, averages, thresholds) goes in `package/built/`,
  written by `package/build.py`: the harness runs `python package/build.py data/train.csv` (from a folder with `data/`
  and `package/`, at most {{BUILD_MINUTES}} minutes, CPU) on the training rows outside the tested groups before every
  `run_student` call, and on all training rows when a round ends. Hand-written constants elsewhere are fine; numbers
  taken from training rows are not (they would leak the tested rows into your student tests). The student never runs
  build.py: `built/` is ready when it starts.
- The student runs code with `python` from its working folder (`package/predict.py`, `input/...`), on CPU, with your
  Python packages. Code may call the model: `from harness_client import ask` (at most {{LLM_CALLS}} calls per example).
  The student has no training data (`data/` does not exist for it): code reads only `package/` and `input/`. The
  package must give a valid answer for every input.

## 5. Your tools

- **Python** (`python`, CPU): numpy, pandas, scipy, scikit-learn, statsmodels, umap-learn, lightgbm, xgboost, torch,
  transformers, matplotlib, seaborn, scikit-image, Pillow, joblib. No internet, no GPU, nothing to install. A shell
  command is stopped after 10 minutes: run longer jobs in the background (`nohup ... > work/log.txt 2>&1 &`). `/tmp`
  is not writable; use `work/`.{{SIGLIP_NOTE}}
- **Look at images**: `read_file` on an image file shows it to you.
- **Score predictions** on training rows: `from harness_client import score; score({"t0001": "...", ...})` (aggregate
  and per-row scores), or the MCP tool `score_predictions(csv="work/preds.csv")`.
- **Run students**: MCP tool `run_student(ids=[...], package="package", label="...")` or
  `from harness_client import run_student`. Fresh students apply a package folder to up to {{DEV_MAX_ROWS}} training
  rows; each tested group's rows are answered by a package whose `built/` was rebuilt without that group, so one call
  can test every row. You get each row's score, answer and gold answer; transcripts are in `student_runs/<call>/`.
- **Ask the model** from code: `from harness_client import ask; ask("...", images=["data/images/x.png"])` (thinking
  off by default; `n=` for several samples).

## 6. Rules

- Write only in `package/`, `work/` and `notes/`. `data/`, this README and `student_runs/` are read-only.
- At the end of each round `package/` must hold your best method so far.
\end{lstlisting}

\paragraph{Teacher: opening message of each round.}
\begin{lstlisting}[style=supplprompt]
Round {{ROUND}} of developing the method.

{{HISTORY}}

{{START}}

{{TIME_LIMIT}}When you are done with this round: make sure `package/` holds your best method so
far, update `notes/JOURNAL.md`, and end with a short summary of what you did. The harness then scores the package on
held-out validation examples (you do not see that score; estimate your progress on your own held-out training rows).
Rounds continue until the harness stops them: end this round with the next untried directions in the journal.
\end{lstlisting}

\paragraph{Teacher: the required analysis.}
\begin{lstlisting}[style=supplprompt]
**Required this round: look at the data and your errors.** Before you change the method, make at least {{K}} figures
with matplotlib and save them as `notes/figs/r{{RR}}_<name>.png`. Open every one with `read_file` (it shows you the
image) and look at it. Useful figures: inputs against outputs on training folds (hold out groups first, as usual);
predictions against the truth on held-out rows (for a sequence answer, over time); errors broken down by group or by
part of the answer; an embedding (PCA / UMAP) of the inputs coloured by the output. Then add a section `## Round {{ROUND}}`
to `notes/ANALYSIS.md`: for each figure, its file name, what it shows, and what you will change or test because of it.
The harness checks that the figures exist, that you opened them and that ANALYSIS.md discusses each one; if not, this
session continues until they are done.
\end{lstlisting}

\paragraph{Teacher: the required problem formulation.}
\begin{lstlisting}[style=supplprompt]
**Also required this round: the problem formulation.** In the `## Round {{ROUND}}` section of `notes/ANALYSIS.md`, add a
part `### Problem formulation` (a few lines; revise it as you learn): what one training example is for your method,
and how many such examples the training data gives you; whether the answer has structure (over time, space, parts or
repeated units) that lets one model be applied at many positions, so that each training row gives many examples
instead of one; and which formulation you use and why. When more than one formulation is possible, compare them on
held-out groups before settling on one.
\end{lstlisting}

\paragraph{Student.}
\begin{lstlisting}[style=supplprompt]
# Your job

You are solving ONE example of the task below. A method for this task has been prepared for you: the folder
`./package` (read-only) holds its instructions (copied below) and any code, models or data they refer to. Follow the
package's instructions to produce the answer for this example.

# The task

{{TASK}}

# The method package

Instructions written for you by the researcher who developed the method on the training examples
(`./package/INSTRUCTIONS.md`):

<package-instructions>
{{INSTRUCTIONS}}
</package-instructions>

# Working rules

- The example's input is in `./input/` (also shown in the user message). `./package` may contain code, trained models
  and data: run its code with `python` (CPU only; numpy, pandas, scipy, scikit-learn, lightgbm, xgboost, torch,
  transformers, matplotlib are installed). Nothing can be installed, and there is no internet.
- Code may also ask the same language model you are: `from harness_client import ask` then `ask("question",
  images=["input/image.jpg"])`. This example allows at most {{LLM_CALLS}} such calls, counted together with your own
  turns.
- Write the final answer to `./answer.txt`: exactly in the task's answer format, and nothing else in that file. If the
  package's code writes it for you, check that the file exists and looks right. Then stop.
- You have a limited number of turns: do what the instructions say, efficiently, and do not explore beyond them.
\end{lstlisting}
\end{document}